\documentclass{article}

\PassOptionsToPackage{numbers, compress}{natbib}

 \usepackage[main, final]{neurips_2026}

\usepackage[utf8]{inputenc}
\usepackage[T1]{fontenc}
\usepackage{microtype}
\usepackage{graphicx}
\usepackage{subcaption}
\usepackage{booktabs} 
\usepackage{tabularx}
\usepackage{hyperref}
\usepackage{url}

\usepackage{amsfonts}       
\usepackage{nicefrac}       
\usepackage{xcolor}         

\usepackage{amsmath}
\usepackage{amssymb}
\usepackage{mathtools}
\usepackage{amsthm}

\usepackage{centernot}
\usepackage{tcolorbox}
\usepackage{enumitem}
\usepackage{multirow}
\usepackage{wrapfig}
\usepackage{colortbl}
\usepackage[normalem]{ulem}
\usepackage{algorithm}
\usepackage{algorithmic}
\usepackage{float}
\setlist[itemize]{align=parleft,left=0pt}

\usepackage{listings}
\usepackage{color}
\usepackage[old]{old-arrows}

\newcommand{\method}{\text{CompJudge}}
\newcommand{\ourdataset}{\text{CompILIAS}}
\newcommand{\camready}[1]{#1}

\newlength{\longwidth}
\newlength{\longheight}
\definecolor{r7}{rgb}{1.0, 1.0, 1.0}
\definecolor{r6}{rgb}{1.0, 1.0, 1.0}
\definecolor{r5}{rgb}{1.0, 1.0, 1.0}
\definecolor{r4}{rgb}{1.0, 1.0, 1.0}
\definecolor{r3}{rgb}{1.0, 1.0, 1.0}
\definecolor{r2}{rgb}{1.0, 1.0, 1.0}
\definecolor{r1}{rgb}{1.0, 1.0, 1.0}

\usepackage{listings}
\usepackage{pifont}
\newcolumntype{g}{>{\columncolor{CuGray}}c}
\newcolumntype{z}{>{\columncolor{CuGray}}l}

\usepackage{xspace}

\def\onedot{.\@\xspace}
 
\def\ie{\emph{i.e}\onedot}

\newcommand{\Sref}[1]{Sec.~\ref{#1}}

\newcommand{\Fref}[1]{Fig.~\ref{#1}}
\newcommand{\Tref}[1]{Table~\ref{#1}}

\newcommand{\by}{{\mathbf{y}}}

\newcommand{\calD}{{\mathcal{D}}}

\newcommand{\be}{\begin{eqnarray}}
\newcommand{\ee}{\end{eqnarray}}
\newcommand{\bee}{\begin{eqnarray*}}
\newcommand{\eee}{\end{eqnarray*}}

\newcommand{\matrixb}{\left[ \begin{array}}
\newcommand{\matrixe}{\end{array} \right]}

\usepackage{etoolbox}
\usepackage{pgf} 
\definecolor{high}{HTML}{76f013}  
\definecolor{low}{HTML}{ec462e}  

\title{CompJudge: Fine-Grained Comparative Evaluation using Multimodal LLM for Subject-Driven Generation}

\author{%
  \camready{Nam Hyeon-Woo}\thanks{\camready{Work done during an internship at Amazon.}} \\
  \camready{Department of Electrical Engineering} \\
  \camready{POSTECH} \\
  \camready{\texttt{hyeonw.nam@gmail.com}} \\
  \And
  \camready{Wenbin Ouyang} \\
  \camready{Amazon} \\
  \camready{\texttt{wenbinoy@amazon.com}} \\
  \And
  \camready{Ciprian Corneanu} \\
  \camready{Amazon} \\
  \camready{\texttt{cipriancorneanu@gmail.com}} \\
}

\begin{document}

\maketitle

\begin{abstract}
Subject-driven generation (SDG) evaluation using multi-modal LLMs (MLLMs) provides better interpretability and stronger alignment with human judgment than traditional embedding-based methods. However, MLLM-as-a-Judge scores are limited in differentiating between error and error-free SDG images. In this paper, we propose $\method$, which overcomes these limitations by introducing comparative capabilities to MLLM-as-a-Judge and recalibrating scores based on comparison results. To rigorously evaluate the correctness of SDG evaluators, we introduce $\ourdataset$, a diagnostic benchmark of triplets (reference, identity-preserving image, identity-degraded image) with verified binary ground-truth labels indicating whether the SDG image preserves the reference identity. We demonstrate improvements of SDG evaluation over existing approaches: 8.9pp on $\ourdataset$ and 10.62--15.98pp on the DreamBench++ dataset. These improvements consistently generalize across diverse MLLM backbones and across subject categories.
\end{abstract}

\section{Introduction}
Subject-driven generation (SDG) aims to synthesize novel images while preserving the identity of a specific subject from a reference image. SDG has diverse applications, including virtual try-on~\citep{han2018viton}, story visualization~\citep{rahman2023make}, personalized video generation~\citep{chan2019everybody}, and facial editing~\citep{ding2023diffusionrig}. High-fidelity subject consistency is critical. For example, in domains like advertising, misrepresentation of a product can damage brand credibility, erode consumer trust, and incur legal liabilities. Thus, accurate evaluation of subject identity preservation is essential.

Traditional SDG evaluation relies on embedding-based metrics such as CLIP~\citep{radford2021learning,hessel2021clipscore} and DINO~\citep{caron2021emerging}. While widely used, these metrics~\citep{salimans2016improved,heusel2017gans} often fail to capture the crucial fine details of subject identity needed to assess true target fidelity, such as text or logos. To overcome these limitations, using MLLMs as evaluators (MLLM-as-a-Judge) has emerged as a promising alternative, leveraging their visual understanding capabilities to score SDG images~\citep{peng2024dreambench}.

MLLM-as-a-Judge uses specific criteria designed for evaluation~\citep{peng2024dreambench, he2025videoscore2thinkscoregenerative, hu2023tifa}.
MLLM-as-a-Judge scores images based on whether they satisfy predefined attributes (\ie, shape, color, texture). While structured, this absolute scoring method suffers from a measurement limitation: the ceiling effect~\citep{cramer2004sage}. Because state-of-the-art SDG models meet the criteria, their scores cluster near the upper end of the score range, making it difficult to discriminate between modern high-performing models. Furthermore, the absolute scores obtained from MLLM-as-a-Judge are unreliable for ranking recent SDG models with subtle yet meaningful differences in identity preservation and visual fidelity.

\begin{wrapfigure}{r}{0.5\linewidth}
    \centering
    \vspace{-5mm}
    \includegraphics[width=\linewidth]{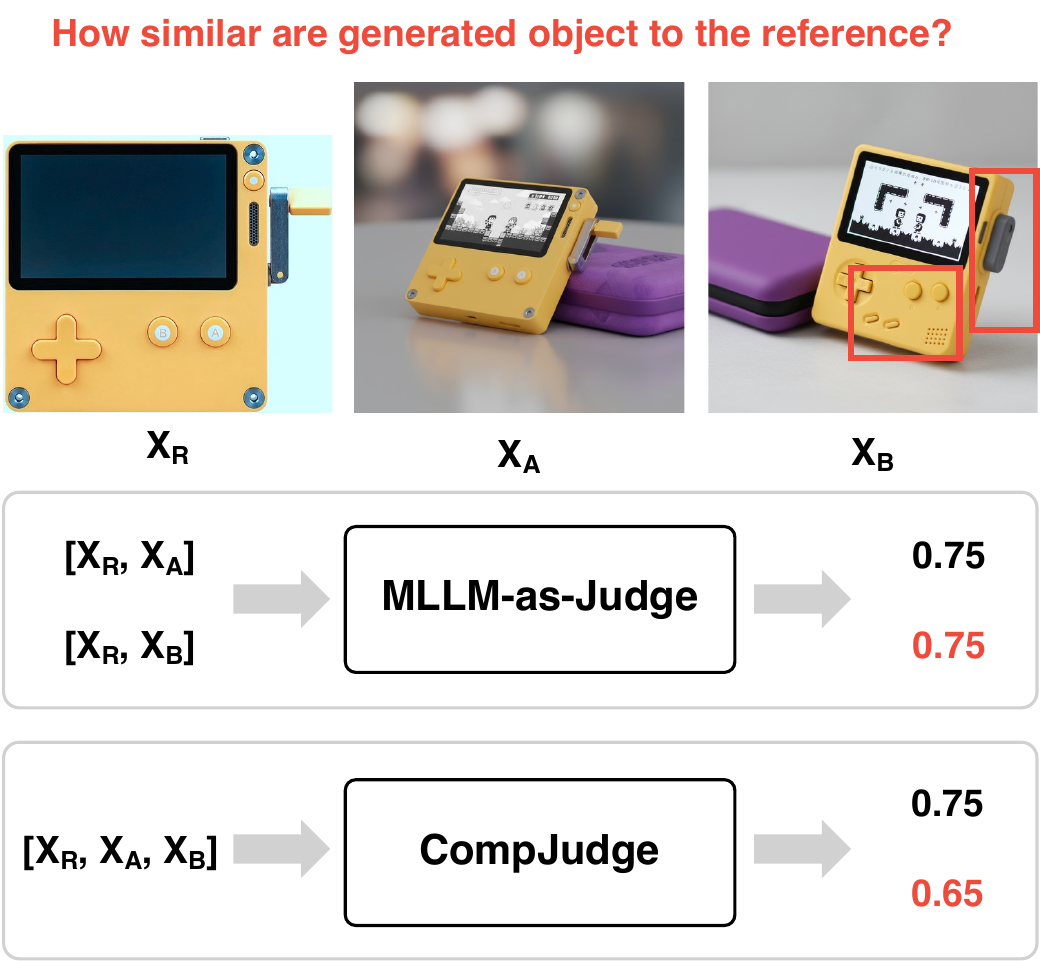}
    \caption{MLLM-as-a-Judge versus our $\method$. $X_R$ is the reference, $X_A$ is an error-free subject, and $X_B$ contains fidelity errors. $\method$ refines the scores by explicit pairwise comparison of $X_{A,B}$ against $X_R$.}
    \label{fig:teaser}
    \vspace{-8mm}
\end{wrapfigure}
To address these challenges, we propose a novel SDG evaluation method that replaces absolute scoring with pairwise comparative scoring within MLLM-as-a-Judge. Our method operates effectively as a modular plugin for existing MLLM-as-a-Judge. We introduce two key components: \emph{Comparative Analysis Module} and \emph{Judge Refinement Module}. 
Instead of scoring an image in isolation, our method compares SDG images to determine relative fidelity as shown in \Fref{fig:teaser}. 

Specifically, the Comparative Analysis Module identifies deviations between the reference and generated images and determines which SDG image in a pair exhibits greater fidelity. Subsequently, the Judge Refinement Module translates these qualitative judgments into calibrated numerical scores using the Bradley-Terry model~\citep{bradley1952rank}, enabling precise quantitative ranking. To maximize the MLLM's discriminatory power, we employ TextGrad~\citep{yuksekgonul2025optimizing}, an automatic prompt-optimization framework, to identify an effective prompt. We formulate \emph{Criticism Loss}, a textual loss function tailored for this comparative task of fine-grained identity discrimination.

Furthermore, to rigorously measure the correctness of SDG evaluators on subtle identity shifts, we introduce $\ourdataset$, a diagnostic benchmark with verified binary ground truth. We evaluate $\method$ on $\ourdataset$ and the DreamBench++ dataset. The results demonstrate that our comparative approach achieves a state-of-the-art accuracy of 85.1\%. These gains generalize across diverse MLLM backbones and across all subject categories. $\method$ not only aligns better with human comparative judgment but also effectively mitigates the ceiling effect by distinguishing fine-grained differences among high-performing SDG models. In summary, we present three jointly-designed contributions for fine-grained SDG evaluation that together form a non-trivial advance for a community where measurement reliability now bottlenecks the comparison of modern generators:
\begin{itemize}
    \item $\method$, an SDG evaluator method composed of a Comparative Analysis Module and a Judge Refinement Module that turn MLLM pairwise judgments into calibrated, discriminative scores;
    \item Prompt-optimization procedure tailored for comparative SDG evaluation, including a Criticism Loss that sharpens the evaluator's fine-grained discriminative power;
    \item $\ourdataset$, a diagnostic benchmark of triplets with verified binary ground truth, providing a rigorous testbed for measuring evaluator correctness on fine-grained identity discrimination.
\end{itemize}

\section{Related work}
\paragraph{Subject Driven Generation (SDG).}
Recent generative models have demonstrated remarkable capabilities in high-quality visual generation~\citep{rombach2022high, podell2023sdxl, peebles2023scalable, kang2023scaling}. Diffusion models, in particular, have proven successful in this domain, catalyzing active research in image editing and enabling unprecedented control over visual content synthesis~\citep{zhu2023tryondiffusion,geng2024visual,avrahami2024chosen,geng2025motion}. The primary goal of SDG is to generate edited images while preserving the identity of a given subject~\citep{chen2022re,li2023blip,chen2023subject,ye2023ip-adapter,kumari2023multi,chen2023disenbooth,wei2023elite,chan2024improving,miao2024subject,chan2024improving,ma2024subject,zhang2024ssr,winter2025objectmate}. \citet{gal2022image} proposed Textual Inversion, which discovers the textual token corresponding to a specific subject identity, while \citet{ruiz2023dreambooth} introduced DreamBooth, which fine-tunes diffusion models to inject subject-specific identity knowledge. 
Alternative methods~\citep{gal2023encoder,razzhigaev2023kandinsky} directly extract subject identity information from visual encoders and inject it into the diffusion model without requiring additional fine-tuning, exemplified by Qwen Image Edit~\citep{wu2025qwen} and Kontext~\citep{labs2025flux}. More recently, NanoBanana~\citep{comanici2025gemini} has emerged as another effective SDG work, gaining widespread adoption in the community due to its strong performance. In this work, we address the challenge of SDG evaluation.

\paragraph{SDG Evaluation.} 
Evaluators for image generation are generally categorized into two types: embedding-based evaluation~\citep{hessel2021clipscore,oquab2023dinov2,simeoni2025dinov3} and MLLM-as-a-Judge frameworks~\citep{hu2023tifa,peng2024dreambench,he2025videoscore2thinkscoregenerative}. Embedding-based evaluation extracts feature vectors from encoders and computes similarity metrics between the subject and SDG images. 
While effective, this approach faces fundamental limitations in reliably measuring fine-grained object identity between images. Fine details are lost while constructing embeddings. For example, visual embeddings often fail to capture text rendering errors.

To address these limitations, MLLM-as-a-Judge frameworks have emerged alongside recent advances in MLLMs. For MLLM-as-a-Judge, the evaluation criteria are provided to the model as a textual description, and it then assesses the images. MLLMs have demonstrated robust visual understanding capabilities, including OCR, visual reasoning, and detailed analysis~\citep{Qwen-VL,Qwen2-VL,Qwen2.5-VL,Qwen3-VL,liu2023visual,achiam2023gpt,team2025gemma,comanici2025gemini}. In the context of SDG evaluation, \citet{peng2024dreambench} have proposed DreamBench++, defining critical evaluation axes (\textit{e.g.}, color, texture, text) where MLLMs generate scores based on an analysis of each dimension. This provides a more comprehensive assessment framework for SDG. However, we observe that MLLM-as-a-Judge cannot correctly rank SDG models in fine-grained comparisons. In this work, we advance prior MLLM-as-a-Judge approaches by introducing comparative analysis modules and the optimization method to produce more reliable scores for comparison scenarios.

\paragraph{Comparative Evaluators.} 
Comparative analysis is widely utilized across various domains, including data annotation~\citep{chen2016overcoming} and model analysis~\citep{dunlap2024describing,shiri2023comprehensive}. In labeling tasks, worker bias often leads to inconsistent scoring among annotators. To mitigate this, \citet{chen2016overcoming} have leveraged pair-wise comparison to obtain continuous values. A similar challenge arises in evaluating generative models: since generation quality is difficult to quantify with absolute values, pair-wise comparison (AB Testing) is often adopted to derive metrics such as win rates.
\citet{jiang2024genai} have proposed an evaluation platform for generative models and introduced prompts to mimic human voting. However, they have observed that MLLMs achieve lower performance due to limited instruction-following and reasoning ability. Unlike previous works, we focus specifically on SDG evaluation, where preserving subject identity is important. We introduce $\ourdataset$, a diagnostic benchmark of triplets for evaluating SDG evaluators, and maximize the evaluator's discriminative power through automatic prompt optimization with our \emph{Criticism Loss}. By integrating comparative analysis into MLLM-as-a-Judge, we observe that MLLM-as-a-Judge can assign the correct judge (\Fref{fig:teaser}).

\section{Method}
  
\begin{wrapfigure}{r}{0.5\linewidth}
    \centering
    \vspace{-\baselineskip}
    \includegraphics[width=\linewidth]{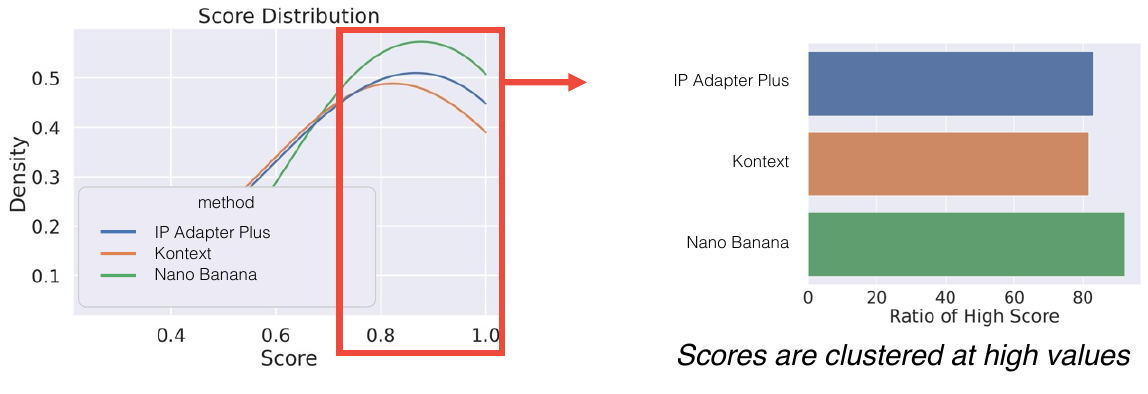}
    \caption{Score plots of DreamBench++. The chart shows that the scores of both outdated and recent models are clustered at high values ($\ge 0.75$). Due to the saturated scores of naive metrics, modern SDG methods are less distinguishable.}
    \label{fig:motivation}
    \vspace{-\baselineskip}
\end{wrapfigure}


\subsection{Motivation}\label{sec:method:motivation}
The \textit{ceiling effect} describes a measurement limitation where the majority achieve near-maximum scores, thereby diminishing the discriminative power~\citep{cramer2004sage}. While previous MLLM-as-a-Judge methods have effectively evaluated SDG models across varying quality levels, they encounter this ceiling effect when assessing recent high-performance models. To validate this phenomenon, we use DreamBench++ to evaluate SDG models, IP Adapter Plus~\citep{ye2023ip-adapter}, Kontext~\citep{labs2025flux}, and Nano Banana~\citep{comanici2025gemini}.

We present the score distributions in \Fref{fig:motivation}. The scores for both outdated and recent models are heavily clustered at the upper bound of the scale. A direct comparison between Kontext (2025) and IP Adapter Plus (2023) reveals a counter-intuitive result: the older model achieves comparable or even higher scores, \camready{contradicting visual inspection}. This raises a fundamental question: \textit{Can we validly conclude that IP Adapter Plus + SDXL outperforms Kontext?} \camready{Our human study suggests otherwise (\Sref{sec:exp:ceiling_effect}).}

To understand this measurement failure, let $y$ denote the actual score of an SDG image $X$ given a reference $X_R$. Without loss of generality, we define the standard MLLM-as-a-Judge process as a function $f$ that maps $X$ to a discrete score set $S$~\citep{peng2024dreambench}:
\begin{equation}
    \camready{f(X \vert X_R) \in S}, \quad \text{where } S = \{0, 1, 2, 3, 4\}.
\end{equation}
Although MLLMs can be prompted to output continuous values, their internal reasoning often collapses into discrete categories (or Likert scales) rather than a true continuum. \camready{This limitation concerns response-based scoring, in which the judge reports its score as text. Logit-based scoring such as Q-Bench~\citep{wu2024q} requires access to token probabilities, and we compare it in \Sref{sec:logit_scoring}.} This introduces a critical limitation, namely indistinguishability despite qualitative differences. Mathematically, the equality of evaluator scores does not imply the equality of actual scores:
\begin{equation}
    f(X_A\vert X_R) = f(X_B\vert X_R) \centernot\implies y_A = y_B.
\end{equation}
We measured the rate of \textit{false equivalence} on our dataset (\Sref{sec:dataset}), where each triplet pairs an identity-preserving image with an identity-degraded one so that $y_A \neq y_B$ holds by construction. False equivalence refers to cases where the evaluator collapses this latent difference into identical scores ($f(X_A) = f(X_B)$). Using DreamBench++, a widely adopted MLLM-as-a-Judge for SDG, false equivalence accounts for 91.18\% of its incorrect predictions, indicating that the dominant failure mode of naive MLLM scoring is the lack of granularity rather than outright rank inversion.

When these tied scores accumulate across samples, the aggregate model ranking can be inverted. Let the aggregate true scores of Model A and B be $E[y_A]$ and $E[y_B]$, and their evaluator scores be $E[f(X_A\vert X_R)]$ and $E[f(X_B\vert X_R)]$. The evaluator's order does not guarantee the true order:
\begin{equation}
    E[f(X_A\vert X_R)] > E[f(X_B\vert X_R)] \centernot\implies E[y_A] > E[y_B].
\end{equation}

Consider an evaluator that rounds scores to the nearest integer. For $\by_A=[1.5, 1.5, 1.5]$ and $\by_B=[2.0, 2.0, 1.4]$, the true scores are $E[y_A]=1.5$ vs. $E[y_B]=1.8$ (Model B is better), but the evaluator produces $[2, 2, 2]$ vs. $[2, 2, 1]$, yielding $E[f(X_A\vert X_R)]=2$ vs. $E[f(X_B\vert X_R)]=1.67$, incorrectly ranking Model A higher. Note that this inversion arises from accumulated ties at $f(\cdot)$; resolving the within-tie identification therefore directly mitigates such ranking errors.


How can we mitigate these inherent limitations? We propose shifting from absolute scoring to pairwise comparison. We introduce a comparator $c$ defined as:
\begin{equation}\label{eq:comp}
c(X_A, X_B \vert X_R) = \mathbf{1}(y_A > y_B) - \mathbf{1}(y_B > y_A).
\end{equation}
Based on this, we define a refined evaluator $g$ that leverages relative differences:
\begin{equation}
g(X_A|X_R) - g(X_B|X_R) \propto \lambda \cdot c(X_A, X_B \vert X_R),
\end{equation}
where $\lambda$ is a scaling hyperparameter, fixed to $\lambda = 1$ throughout this work. By directly estimating the probability of one image being better than another, we address the measurement limitation of absolute scoring. Our goal is to enhance the MLLM-as-a-Judge with this comparative capability, enabling precise and order-preserving evaluations.

\begin{figure*}[t]
    \centering
    \includegraphics[width=1.0\linewidth]{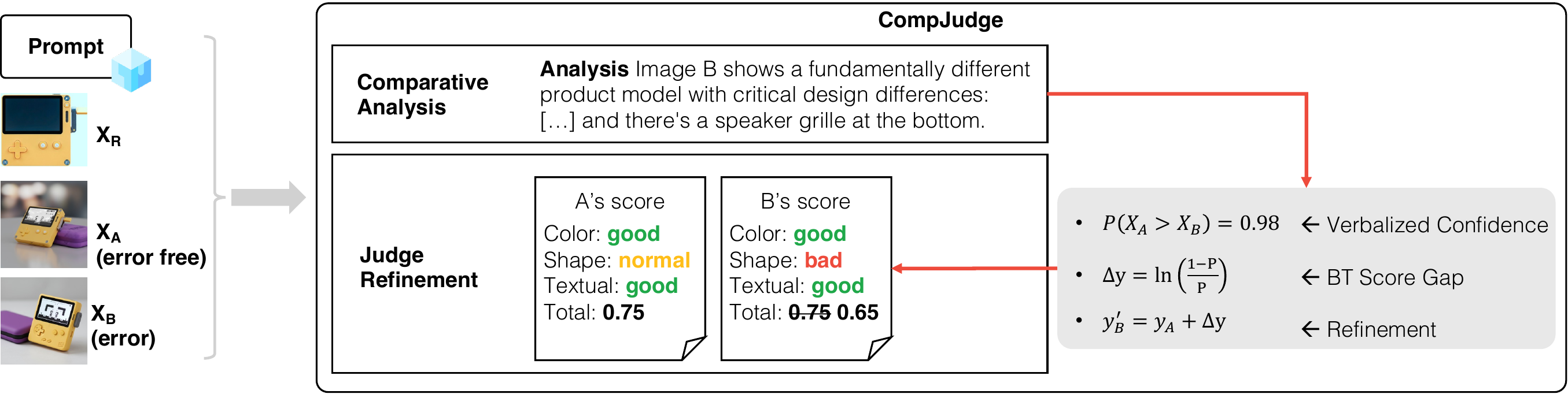}
    \caption{$\method$ is composed of Comparative Analysis and Judge Refinement Modules that enable an MLLM to perform comparative analysis. 
    Given the reference $X_R$ and two images $X_{A/B}$, DreamBench++ assigns identical scores even though $X_B$ should rank below $X_A$. $\method$ resolves this via pairwise comparison and Bradley-Terry score refinement.}
    \label{fig:method}
\end{figure*}

\begin{figure*}[t]
    \centering
    \includegraphics[width=1.0\linewidth]{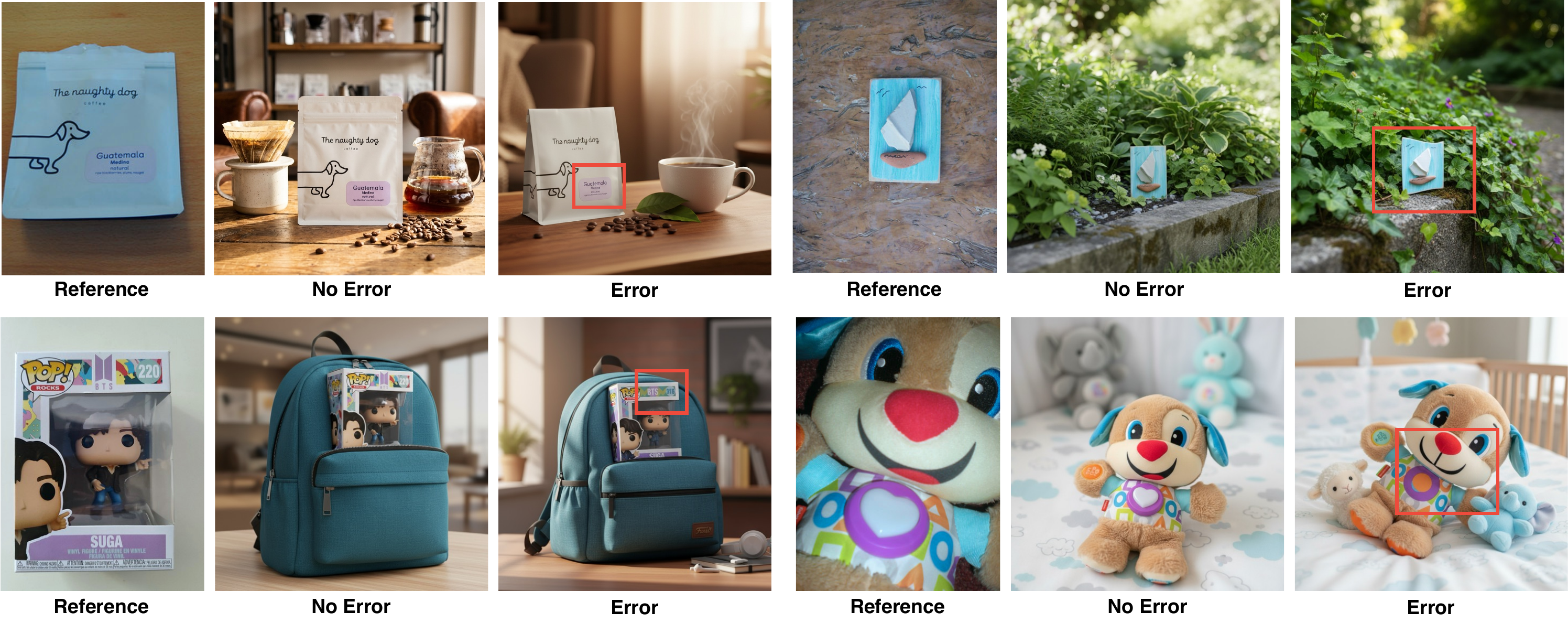}
    \caption{Representative triplets from $\ourdataset$. Each example shows a reference $X_R$ alongside two SDG images $\{X_A, X_B\}$, one identity-preserving and one identity-degraded. The two outputs differ only by fine-grained artifacts, such as minor text rendering errors, subtle logo distortions, or small texture shifts, requiring evaluators to perform fine-grained discrimination rather than detect obvious failures.}
    \label{fig:samples}
\end{figure*}

\subsection{$\method$}\label{sec:method:compjudge}
$\method$ is composed of two components: \emph{Comparative Analysis Module} ($c(\cdot, \cdot)$) and the \emph{Judge Refinement Module} ($g(\cdot)$). The Comparative Analysis Module performs a pairwise comparison. The Judge Refinement Module utilizes the outcome of this comparison to recalibrate the scores. 

\paragraph{Comparative Analysis Module.}
Let $X_R$ denote the reference subject image, and let $X_A$ and $X_B$ represent SDG images. Suppose that the initial evaluator assigns identical scores to both images ($f(X_A|X_R) = f(X_B|X_R)$). Leveraging the multi-image processing capabilities of MLLMs, we feed the triplet $(X_R, X_A, X_B)$ into the model. The MLLM scrutinizes fine-grained discrepancies between the reference $X_R$ and the generated candidates $(X_A, X_B)$ to determine which image exhibits superior preservation of subject identity. As shown in \Fref{fig:method}, the module produces an Analysis that describes the observed identity-preservation errors.

\paragraph{Judge Refinement Module.}
After the Comparative Analysis Module identifies the superior candidate (\ie, $X_A$ outperforms $X_B$), we quantify the certainty of this judgment using verbalized confidence~\citep{lin2022teaching, xiong2024can, tian-etal-2023-just}. We prompt the MLLM to output a probability score $P(X_A \succ X_B)$, representing the likelihood that $X_A$ is superior to $X_B$ given $X_R$. $P$ serves as a probabilistic estimate of $c$, providing a continuous signal for the BT-based refinement below. \camready{This use of $P$ is consistent with the limitation discussed in \Sref{sec:method:motivation}. $P$ is not an absolute score of a single image but the confidence of a relative decision made with the competing candidate in view, and it enters the refined score only through the BT gap below. We validate this confidence against empirical correctness in \Sref{sec:exp:calibration}.}
We then transform this probability into a relative score adjustment using the BT model, a standard probabilistic framework for pairwise comparisons. Letting $\Delta y = y_B - y_A$ denote the score gap, the BT model relates the preference probability to the gap as:
\begin{equation}
    P\left(X_A \succ X_B\right) = \frac{1}{1+\exp{\left(\Delta y\right)}}.
\end{equation}
From this equation, the difference in latent scores can be derived as:
\begin{equation} 
   \Delta y = \ln \left(\frac{1 - P\left(X_A \succ X_B\right)}{P\left(X_A \succ X_B\right)}\right),
\end{equation}
where $P\left(X_A \succ X_B\right)$ is clipped to $[\varepsilon, 1-\varepsilon]$ with a small $\varepsilon > 0$ for numerical stability. Consequently, we compute the refined score $y'_B$ by adjusting the baseline score $y_A$ with the difference:
\begin{equation} 
    y'_B = y_A + \Delta y.
\end{equation}
\camready{Refinement is applied only among images that share the same initial score, and the accumulated adjustment within such a group is bounded so that refined scores never cross into an adjacent score level.\footnote{We use $\varepsilon = 10^{-4}$. Initial scores are placed on a scale where adjacent levels of $S$ differ by $10$, and if the accumulated adjustment in a group reaches $10$, all adjustments in the group are rescaled to sum to $\ln((1-\varepsilon)/\varepsilon) \approx 9.21$.}} Through this process, we convert qualitative preferences into a calibrated numerical difference. As shown in \Fref{fig:method}, the score is refined; the full algorithm is presented in Algorithm~\ref{alg:ours}. Comparisons follow a sort-based procedure, requiring $\mathcal{O}(N\log N)$ pairwise queries in the number $N$ of compared SDG models. Latency analysis is provided in \Sref{sec:cost}.

\begin{wrapfigure}{r}{0.30\linewidth}
\vspace{-\baselineskip}
\centering
\includegraphics[width=\linewidth]{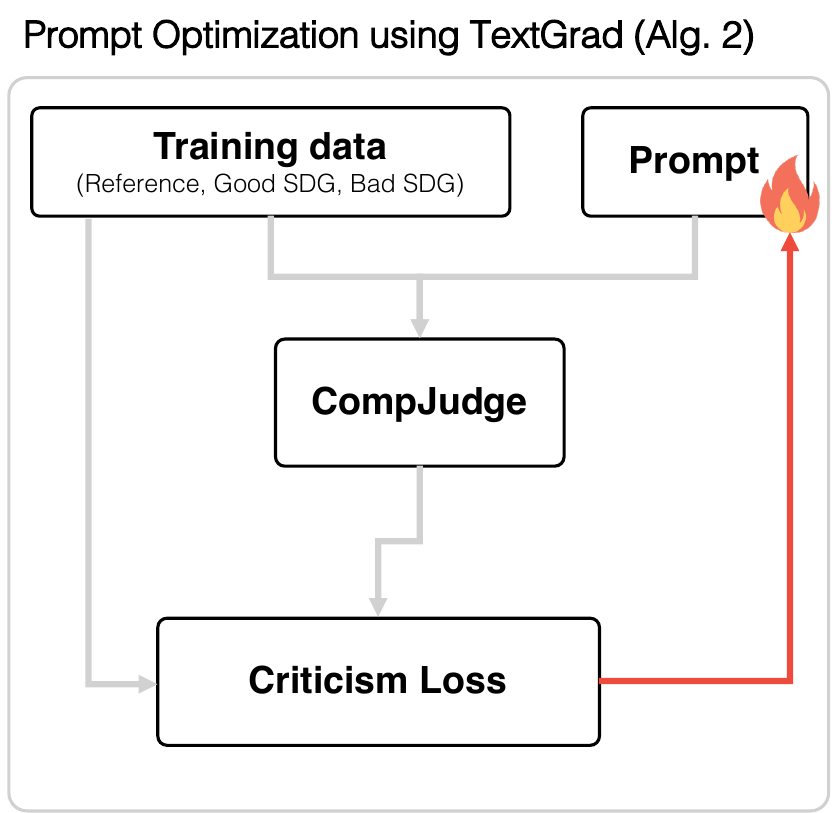}
\caption{Prompt optimization with Criticism Loss.}
\label{fig:prompt_optimization}
\end{wrapfigure}
\paragraph{Prompt Optimization.}
To maximize the discriminative power of our comparative analysis, we optimize the prompt using TextGrad~\citep{yuksekgonul2025optimizing}, an automatic prompt optimization framework. The optimization process consists of three steps:
(1) \emph{Prediction:} Given a triplet $(X_R, X_A, X_B)$ and the current prompt $p_t$, the MLLM generates a comparative response.
(2) \emph{Loss and Feedback:} An external MLLM evaluates the prediction against the ground-truth label to compute a textual ``loss'' and generates feedback for improvement.
(3) \emph{Update:} The optimizer MLLM updates the prompt from $p_t$ to $p_{t+1}$ based on the feedback.
As illustrated in \Fref{fig:prompt_optimization}, the loss function is specifically tailored to the comparative analysis task and is computed on a held-out subset of $\ourdataset$ (\Sref{sec:dataset}) comprising 36 training and 20 validation triplets, disjoint from all evaluation sets used in our experiments. Note that this optimization is an offline process; the derived prompt remains static during the inference phase of SDG evaluation. The pseudo-code is provided in Algorithm~\ref{alg:prompt}, and further details are available in \Sref{sec:prompt_optimization} of the appendix.

\subsection{$\ourdataset$, a diagnostic benchmark for SDG evaluators}\label{sec:dataset}
We introduce $\ourdataset$, a \emph{diagnostic benchmark} for measuring the correctness of SDG evaluators. Unlike standard SDG datasets, $\ourdataset$ provides a controlled test set with verified binary ground truth. Each triplet $\{X_R, X_A, X_B\}$ contains one identity-preserving and one identity-degraded image, paired with a label $b = 1(X_A \succ X_B)$ where $1(\cdot)$ is the indicator function. This design enables direct measurement of whether an evaluator can distinguish error-free from error-containing images. \camready{$\ourdataset$ therefore tests whether an evaluator detects verified identity errors. Its degradations are designed to mimic identity-error types observed in real SDG outputs, but we do not claim that they reproduce the precise appearance or frequency of natural failures. We evaluate real SDG outputs separately in \Sref{sec:exp:general:alignment_human}.}

\paragraph{Triplet Examples and Difficulty.}
Figure~\ref{fig:samples} shows representative triplets. The identity-degraded image differs from the identity-preserving image only by fine-grained artifacts, such as minor text rendering errors. These triplets capture how modern SDG models actually fail, namely with subtle deviations. Absolute-scoring metrics miss these deviations.

\paragraph{Annotation Quality and Hard Filtering.}
$\ourdataset$ is the product of a deliberately strict filtering protocol. Each candidate triplet was independently labeled by two annotators, with a Cohen's Kappa of 0.6375 between annotators. To guarantee unambiguous ground truth, we then applied a strict consensus filter: any triplet flagged by even one annotator was excluded, resulting in a 72\% elimination rate. The final benchmark contains 1{,}114 high-quality triplets; the reference images are sourced from the ILIAS instance-retrieval dataset~\citep{kordopatis2025ilias}.

\paragraph{Grounded in Real SDG Errors.}
The error categories covered by $\ourdataset$ are not chosen arbitrarily; they are identified empirically. We performed a two-stage characterization of real SDG failure modes: (i) an in-house analysis by 30 internal evaluators (including scientists, advisors, product managers, engineers, and UX designers) on 1{,}000 SDG outputs, yielding eight fine-grained error categories; and (ii) a large-scale MTurk validation on two architecturally distinct generators (Nano Banana Pro and Flux 2), covering 1{,}498 products with four prompts each, with three workers per sample and approximately 18{,}000 total annotations ($1{,}498 \times 4 \times 3$), confirming that all eight categories appear on both SDG models with broadly similar distributions. $\ourdataset$ provides a controlled dataset grounded in the actual failure modes observed in modern SDG outputs. \camready{This taxonomy determines which error types $\ourdataset$ covers, not their relative frequency.} Full per-category statistics and the MTurk study methodology are provided in \Sref{sec:data_pipeline} and \Sref{sec:mturk}.

\section{Experiments}\label{sec:experiments}

This section reports our main empirical findings, covering pairwise comparison effectiveness against baselines (\Sref{sec:exp:general}), comparison with ensemble aggregation (\Sref{sec:exp:ensemble}), calibration of verbalized probabilities (\Sref{sec:exp:calibration}), prompt optimization analysis (\Sref{sec:exp:prompt_optimization}), and ceiling effect mitigation (\Sref{sec:exp:ceiling_effect}). The appendix further establishes prompt transferability across optimizer-backbone combinations (\Sref{sec:transferability}), modular extension to prompt-following on $\ourdataset$-PF (\Sref{sec:compilias_pf}).

\subsection{General effectiveness}\label{sec:exp:general}
For embedding-based baselines we use CLIP~\citep{radford2021learning}, DINO~\citep{caron2021emerging}, DINOv2~\citep{oquab2023dinov2}, DINOv3~\citep{simeoni2025dinov3}, and LoftUp~\citep{Huang_2025_ICCV}. For MLLM-as-a-Judge we adopt DreamBench++~\citep{peng2024dreambench}, adapted to output a verbal score (\textit{e.g.}, ``good'') instead of a numerical one. Unless noted, the MLLM is Claude Sonnet 4.5 with temperature $0$, and the prompt is optimized once on Claude Sonnet 3.7 (\Sref{sec:prompt_optimization}).

\paragraph{Evaluation protocol.} We report pairwise comparison accuracy. For each triplet, the evaluator receives $1$ point for identifying the identity-preserving candidate, $0$ for the wrong choice, and $0.5$ when it assigns equal scores to the two candidates. We assign $0.5$ to ties because absolute-scoring evaluators like DreamBench++ are not designed for discriminative ranking on our challenging triplets. \camready{Unless otherwise stated, we use this lenient rule, which favors tie-prone absolute-scoring evaluators such as DreamBench++ because $0.5$ equals the expected accuracy of random tie-breaking.} \camready{\Tref{tab:our_dataset} also reports a strict rule that counts every tie as incorrect.} \camready{Because $\method$ refines the absolute scores of the base judge (DreamBench++) rather than replacing them, every image retains an absolute score, and model-level scores are their averages per SDG model, normalized to $[0, 1]$.}

\begin{table}[t]
\centering
\begin{minipage}[t]{0.45\linewidth}
    \centering
    \caption{Pairwise comparison accuracy on $\ourdataset$. Ours outperforms both embedding-based evaluators and MLLM-as-a-Judge. \camready{Lenient assigns $0.5$ to ties, and Strict counts ties as incorrect. A single value is shown for evaluators that never produce ties.}}
    \label{tab:our_dataset}
    \resizebox{\linewidth}{!}{%
    \begin{tabular}{llcc}
    \toprule
        \multicolumn{2}{c}{Evaluator} & \multicolumn{2}{c}{Accuracy [\%]} \\
        \multicolumn{1}{c}{Approach} & \multicolumn{1}{c}{Method} & \camready{Lenient} & \camready{Strict} \\\midrule
        \multirow{5}{*}{Embedding} & CLIP & \multicolumn{2}{c}{60.95} \\
        & DINO & \multicolumn{2}{c}{62.83} \\
        & DINOv2 & \multicolumn{2}{c}{61.67} \\
        & DINOv3 & \multicolumn{2}{c}{66.15} \\
        & LoftUp (DINOv2) & \multicolumn{2}{c}{54.76} \\\midrule
        \multirow{3}{*}{MLLM} & DreamBench++ & 76.17 & \camready{56.19} \\
        & Verbal Score & 76.70 & \camready{57.18} \\
        & $\method$ (Ours) & \multicolumn{2}{c}{\textbf{85.10}} \\
    \bottomrule
    \end{tabular}}
\end{minipage}\hfill
\begin{minipage}[t]{0.48\linewidth}
    \centering
    \caption{Impact of other MLLM backbones. Regardless of MLLM backbones, ours improves MLLM-as-a-Judge.}
    \label{tab:diff_size}
    \resizebox{\linewidth}{!}{%
    \begin{tabular}{l cc}
    \toprule
        Evaluation Method & MLLM & Accuracy [\%] \\ \midrule
        DreamBench++  & \multirow{3}{*}{Claude 4.0}& 72.76 \\
        Verbal Score & & 69.97 \\
        $\method$ & & \textbf{80.61} \\ \midrule
        DreamBench++  & \multirow{3}{*}{Claude 4.5} & 76.17 \\
        Verbal Score & & 76.70 \\
        $\method$ & & \textbf{85.10} \\ \midrule
        DreamBench++  & \multirow{3}{*}{GPT 5 Mini} & 77.34 \\
        Verbal Score & &  73.65\\
        $\method$ & & \textbf{90.80} \\
    \bottomrule
    \end{tabular}}
\end{minipage}
\end{table}

\subsubsection{Pairwise comparison effectiveness}
\label{sec:exp:general:pairwise_comparison}
\begin{wraptable}{r}{0.42\linewidth}
\centering
\caption{\camready{DreamBench++ given the same triplet with forced choice (Claude Sonnet 4.5).}}
\label{tab:same_format}
\resizebox{\linewidth}{!}{%
\camready{%
\begin{tabular}{l ccc}
\toprule
    Evaluator & A/B & B/A & Avg. \\ \midrule
    DreamBench++ & 80.25 & 71.10 & 75.68 \\
    $\method$ (Ours) & 83.75 & 86.45 & \textbf{85.10} \\
\bottomrule
\end{tabular}}}
\end{wraptable}
\Tref{tab:our_dataset} reports pairwise comparison accuracy on $\ourdataset$. Even the strongest embedding-based evaluator, DINOv3, reaches only 66.15\% and falls short of DreamBench++ (76.17\%) and its Verbal Score variant (76.70\%). \emph{$\method$ achieves 85.10\%, an 8.93pp gain over DreamBench++}. \camready{Under the strict rule, DreamBench++ drops to 56.19\% while $\method$ remains at 85.10\%, widening the gap to 28.91pp.} $\method$ thus captures the fine-grained identity errors that absolute-scoring evaluators conflate. \camready{Is the gap due to DreamBench++ scoring each candidate separately? We give DreamBench++ the same triplet and require it to score the better candidate strictly higher. The gap remains at 9.42pp (\Tref{tab:same_format}).}

\subsubsection{Backbone independence}
\label{sec:exp:general:backbone_dependency}
In \Tref{tab:diff_size}, we show the robustness of our approach to various underlying MLLM backbones. \emph{Irrespective of the specific MLLM version employed, our method consistently delivers performance improvements}, demonstrating its model-agnostic effectiveness.

\begin{figure}[t]
    \centering
    \includegraphics[width=1.0\linewidth]{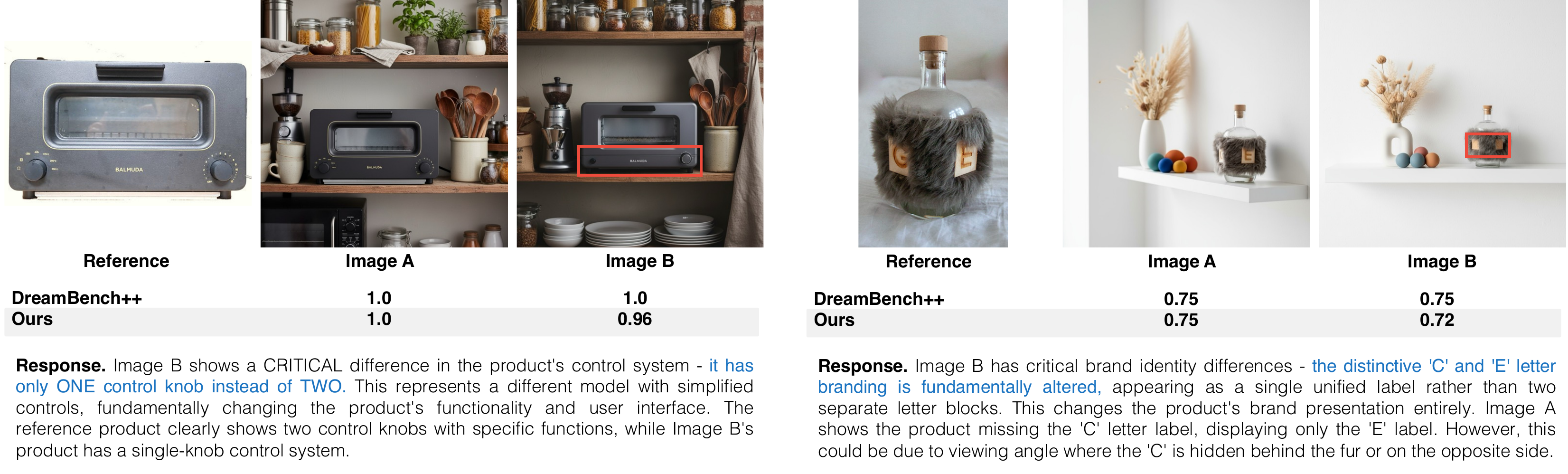}
    \caption{Qualitative comparison of scoring behaviors. While DreamBench++ assigns identical scores despite obvious artifacts, our method detects these defects through comparative analysis and refines the score, providing the reasoning for the adjustment.}
    \label{fig:response}
\end{figure}

\subsubsection{Alignment with human judgement}
\label{sec:exp:general:alignment_human}

\camready{Because our prompt is optimized on $\ourdataset$, its held-out accuracy alone could overstate performance on natural SDG failures. The MLLM weights remain frozen, and the final prompt describes a general identity-comparison procedure without referring to the degradation operations used to construct $\ourdataset$ (\Sref{sec:prompts}). We therefore apply this prompt without modification to the DreamBench++ dataset, which is independently constructed from real SDG outputs with human labels. This includes the Animal and Human categories, although the prompt uses product-oriented wording. We evaluate pairwise comparison accuracy on a filtered subset} where two human annotators agreed which generated image is closer to the reference. As \Tref{tab:pairwise_dreambench} shows, $\method$ achieves substantial improvements on every subject category: +15.98pp on Animal, +10.62pp on Human, and +12.30pp on Object. These gains confirm that \emph{$\method$ enhances alignment with human judgment in fine-grained comparisons}\camready{, and that the improvement transfers beyond the controlled $\ourdataset$ construction}.

A specific case illustrates how pairwise scoring captures human preferences. $\method$ matches the human and DreamBench++ ordering on most SDG models in \Tref{tab:dreambench}; the one ranking change is that BLIP Diffusion moves above DreamBooth. Recomputing the pairwise win rate from raw DreamBench++ human scores reveals that \emph{BLIP Diffusion wins 57.71\% of head-to-head comparisons against DreamBooth}. The reversal therefore captures a comparative preference that absolute scoring smooths out, namely what humans actually choose in head-to-head comparisons.

\subsubsection{Qualitative examples}
\label{sec:exp:general:qualitative_examples}
In \Fref{fig:response}, we show comparison examples between $\method$ and DreamBench++. We observe that DreamBench++ assigns identical scores to image pairs, even when one clearly exhibits visible defects. This reflects that absolute scoring without comparison is prone to inconsistency, mirroring the cognitive biases often found in human annotation~\citep{chen2016overcoming}. In contrast, \emph{$\method$ effectively calibrates these initial scores to reflect the true quality difference}. Furthermore, the response explicitly includes the rationale for this refinement. The MLLM successfully identifies specific generation artifacts, providing interpretable feedback alongside the adjusted scores.

\begin{table}[t]
\centering
\begin{minipage}[t]{0.45\linewidth}
    \centering
    \caption{Pairwise comparison accuracy on DreamBench++. $\method$ consistently improves over DreamBench++ across all subjects.}
    \label{tab:pairwise_dreambench}
    \resizebox{0.8\linewidth}{!}{%
    \begin{tabular}{l c c}
    \toprule
        Subject & DreamBench++ & $\method$ \\ \midrule
        Animal & 71.23 & \textbf{87.21} \\
        Human & 81.97 & \textbf{92.59} \\
        Object & 79.13 & \textbf{91.43} \\
    \bottomrule
    \end{tabular}}
\end{minipage}\hfill
\begin{minipage}[t]{0.5\linewidth}
    \centering
    \caption{Evaluation scores on the DreamBench++ dataset. Rank is shown in brackets.}
    \label{tab:dreambench}
    \resizebox{\linewidth}{!}{%
    \begin{tabular}{l c c c}
    \toprule
        SDG Method & Human & DreamBench++ & $\method$ \\ \midrule
        IP Adapter Plus & \cellcolor{r1} 0.6863 (1) & \cellcolor{r1} 0.7624 (1)& \cellcolor{r1} 0.7215 (1)\\
        DreamBooth LoRA & \cellcolor{r2}0.5077 (2) & \cellcolor{r2}0.5440 (2)& \cellcolor{r2}0.4900 (2)\\
        IP Adapter & \cellcolor{r3}0.4940 (3) & \cellcolor{r3}0.5094 (3)& \cellcolor{r3}0.4791 (3)\\
        BLIP Diffusion & \cellcolor{r5}0.4556 (5) & \cellcolor{r5}0.4714 (5)& \cellcolor{r4}0.4756 (4)\\
        DreamBooth & \cellcolor{r4}0.4623 (4)& \cellcolor{r4}0.4906 (4)& \cellcolor{r5}0.4324 (5)\\
        Emu2 & \cellcolor{r6}0.3623 (6) & \cellcolor{r6}0.4470 (6)& \cellcolor{r6}0.3965 (6)\\
        Textual Inversion & \cellcolor{r7}0.2654 (7) & \cellcolor{r7}0.3030 (7)& \cellcolor{r7} 0.2721 (7) \\
    \bottomrule
    \end{tabular}}
\end{minipage}
\end{table}


\subsection{Comparison with ensemble baselines}\label{sec:exp:ensemble}
A natural alternative to our BT-based refinement is to aggregate multiple MLLM judgments via Product-of-Experts (PoE), treating different evaluation attributes or different MLLM backbones as independent experts. We compare $\method$ against two PoE variants: (i) PoE over per-attribute scores (DreamBench++'s shape, color, and texture scores from Claude Sonnet 4.5), and (ii) PoE over per-backbone judgments (the three backbones in \Tref{tab:diff_size}). For each pair $(X_A, X_B)$, each expert outputs a score in $[0,1]$, and we aggregate these scores across experts by their product. As shown in \Tref{tab:poe}, both PoE variants underperform $\method$, demonstrating that the BT-based refinement of pairwise comparisons captures discriminative signals that simple ensembling cannot.

\begin{table}[t]
\centering
\begin{minipage}[t]{0.4\linewidth}
    \centering
    \caption{Comparison with PoE-based ensemble aggregation on $\ourdataset$.}
    \label{tab:poe}
    \resizebox{0.8\linewidth}{!}{%
    \begin{tabular}{l c}
    \toprule
        Method & Accuracy [\%] \\ \midrule
        PoE (attributes) & 73.88 \\
        PoE (backbone) & 78.00 \\
        $\method$ (Ours) & \textbf{85.10} \\
    \bottomrule
    \end{tabular}}
\end{minipage}\hfill
\begin{minipage}[t]{0.55\linewidth}
    \centering
    \caption{Prompting vs. image order. Comparison with GenAI~\citep{jiang2024genai}. A/B and B/A denote the order combination.}
    \label{tab:genai}
    \resizebox{0.8\linewidth}{!}{%
    \begin{tabular}{l c ccc}
    \toprule
        \multirow{2}{*}{Prompt} & \multirow{2}{*}{MLLM} & \multicolumn{3}{c}{Accuracy [\%]} \\
        & & A/B & B/A & Average \\ \midrule
        $\method$ Prompt & \multirow{2}{*}{Claude 4.0} & 80.07 & 81.15 & \textbf{80.61} \\
        GenAI Prompt  & & 60.23 & 85.19 & 72.71\\ \midrule
        $\method$ Prompt& \multirow{2}{*}{Claude 4.5} & 83.75 & 86.45 & \textbf{85.10} \\
        GenAI Prompt  & & 71.10 & 83.30 & 77.20 \\
    \bottomrule
    \end{tabular}}
\end{minipage}
\end{table}

\subsection{Calibration of verbalized probabilities}\label{sec:exp:calibration}
Our Judge Refinement Module uses the verbalized probabilities produced by MLLM judges as inputs to the Bradley-Terry model. We measure the Expected Calibration Error (ECE) on $\ourdataset$ and observe ECE $= 0.061$ for Claude 4.0 and ECE $= 0.108$ for Claude 4.5, well within the operating range required for BT-based ranking. Post-hoc calibration techniques such as ensembling or Platt scaling could further sharpen the probability estimates and remain a promising future direction.

\subsection{Prompt optimization}
\label{sec:exp:prompt_optimization}
To isolate the contribution of prompt design, we replace our optimized prompt with GenAI~\cite{jiang2024genai}, a prompt designed for A/B testing, while keeping the method fixed. \Tref{tab:genai} reports the results.

Our optimized prompt outperforms GenAI by 7.9pp with Claude 4.5 (85.1\% vs.\ 77.2\%), and remains robust to the order of target images.
As shown in \Tref{tab:genai}, the gap between A/B and B/A orderings is only 1.08-2.70pp for our prompt versus 12.20-24.96pp for GenAI, roughly an order of magnitude lower. This demonstrates that \emph{systematic prompt optimization discovers a transitivity-tolerant comparator that yields both higher accuracy and consistent sequential refinement (Algorithm~\ref{alg:ours})}. Additional analyses of cross-optimizer and cross-backbone transferability (\Sref{sec:transferability}) and of modular extension to prompt-following evaluation on $\ourdataset$-PF (\Sref{sec:compilias_pf}) are reported in the appendix.

\camready{\Tref{tab:component_ablation} isolates each component under the same backbone. Replacing absolute scoring with pairwise comparison using the generic GenAI prompt yields 77.20\%. Optimizing this prompt with TextGrad and a binary correct/incorrect loss adds 1.3pp, and replacing the loss with our Criticism Loss adds a further 6.6pp. The Bradley-Terry refinement is not listed because pairwise accuracy measures the decision made before refinement and is therefore unchanged by it. We instead evaluate the refinement through calibration (\Sref{sec:exp:calibration}) and alignment with human judgment (\Sref{sec:exp:general:alignment_human}). QuickSort only schedules the pairwise comparisons for $N$ candidates with $\mathcal{O}(N\log N)$ queries.}

\begin{figure}[t]
    \centering
    \includegraphics[width=1.0\linewidth]{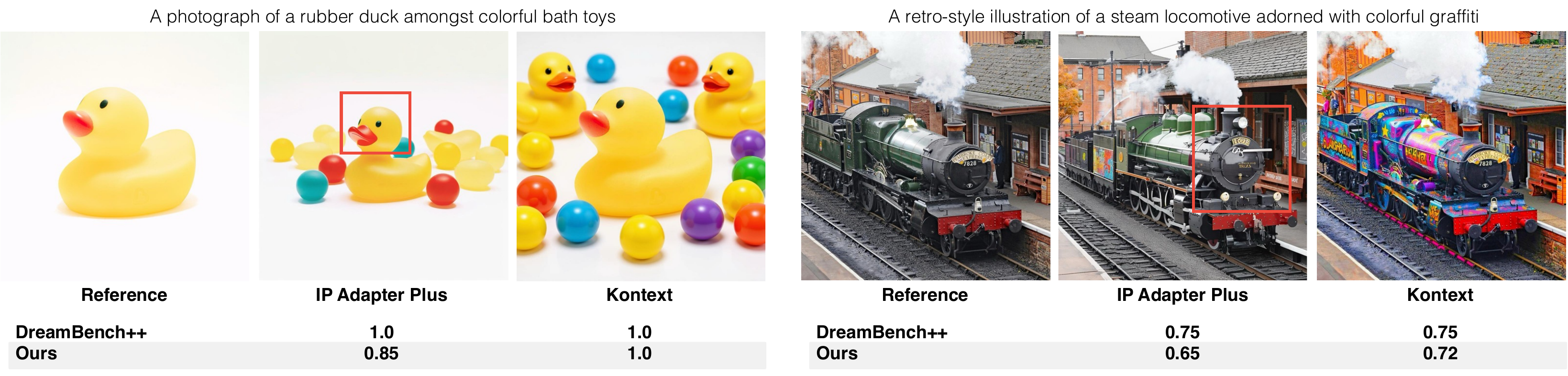}
    \caption{Samples of scores of IP Adapter Plus and Kontext. Our method adjusts the score considering the object identity.}
    \label{fig:model-comparison}
\end{figure}

\begin{table}[t]
\centering
\begin{minipage}[t]{0.48\linewidth}
    \centering
    \caption{\camready{Component ablation on $\ourdataset$ (Claude Sonnet 4.5).}}
    \label{tab:component_ablation}
    \resizebox{\linewidth}{!}{%
    \camready{%
    \begin{tabular}{l c}
    \toprule
        Configuration & Acc. [\%] \\ \midrule
        Absolute scoring (DreamBench++) & 76.17 \\
        + Pairwise comparison (GenAI prompt) & 77.20 \\
        + TextGrad (binary loss) & 78.50 \\
        + Criticism Loss ($\method$) & \textbf{85.10} \\
    \bottomrule
    \end{tabular}}}
\end{minipage}\hfill
\begin{minipage}[t]{0.48\linewidth}
    \centering
    \caption{Percentage of samples with high ($\geq 0.75$) and maximum ($= 1.0$) score.}
    \label{tab:ratio}
    \resizebox{\linewidth}{!}{%
    \begin{tabular}{l cc cc}
    \toprule
        \multirow{2}{*}{SDG Method}& \multicolumn{2}{c}{Score $\ge 0.75$ } & \multicolumn{2}{c}{Score $= 1.0$} \\
         & DreamBench++  & Ours & DreamBench++  & Ours \\ \midrule
        IP Adapter Plus & 83.12 & 52.25 & 42.86 & 6.49\\
        Kontext & 81.82	& 61.04 & 35.06 & 23.38 \\
        Nano Banana & 92.21	& 71.42 & 46.75 & 29.87\\
    \bottomrule
    \end{tabular}}
\end{minipage}
\end{table}

\begin{table}[t]
\centering
\begin{minipage}[t]{0.48\linewidth}
    \centering
    \caption{Evaluation of SDG models. Rank is shown in brackets.}
    \label{tab:model_comparison}
    \resizebox{\linewidth}{!}{%
    \begin{tabular}{l c c}
    \toprule
        SDG Method & DreamBench++ & $\method$ \\ \midrule
        Nano Banana (2025) & \cellcolor{r1} 0.837 (1)& \cellcolor{r1} 0.816 (1)\\
        Kontext (2025) & \cellcolor{r7} 0.773 (3)& \cellcolor{r4} 0.764 (2)\\
        IP Adapter Plus (2023) & \cellcolor{r4} 0.808 (2)& \cellcolor{r7} 0.737 (3)\\
    \bottomrule
    \end{tabular}}
\end{minipage}\hfill
\begin{minipage}[t]{0.48\linewidth}
    \centering
    \caption{\camready{Human study on identity preservation between Kontext and IP Adapter Plus (SDXL). Four annotators judged ten pairs per subset.}}
    \label{tab:human_study}
    \resizebox{.9\linewidth}{!}{%
    \camready{%
    \begin{tabular}{l c}
    \toprule
        Pair subset & Kontext preferred [\%] \\ \midrule
        Prompt-following & 90.0 (36/40) \\
        Randomly sampled & 60.0 (24/40) \\
    \bottomrule
    \end{tabular}}}
\end{minipage}
\end{table}

\subsection{The ceiling effect}
\label{sec:exp:ceiling_effect}

In \Tref{tab:ratio}, we measure the concentration of high scores in the score distribution. \emph{The results demonstrate that $\method$ reduces the ratio of high scores.} Specifically, under DreamBench++, IP Adapter Plus exhibits an excessively high score concentration (83.12\%).
With the application of our method, these metrics are effectively normalized to 52.25\%. 

In \Tref{tab:model_comparison} we rank models using DreamBench++ and $\method$.  We follow the same setting as in \Fref{fig:motivation}. 
Unlike DreamBench++, $\method$ assigns the higher score to Kontext, a more recent model. Figure~\ref{fig:model-comparison} shows how our model refines the judgment of DreamBench++. For instance, in the first image of the duck toy, IP Adapter Plus shows a shape error; in the second image of the train, IP Adapter Plus shows low-quality text rendering. \emph{$\method$ assigns a higher score to Kontext than to IP Adapter Plus, which \camready{agrees with human judgment (\Tref{tab:human_study}).}}

\section{Conclusion}
Existing MLLM-as-a-Judge methods for SDG suffer from a critical measurement limitation, namely the inability to discriminate among high-performing models, which produces the ceiling effect and incorrect model rankings. We introduce $\method$, a comparison-based evaluator that addresses this through explicit Comparative Analysis, Bradley-Terry score refinement, and a Criticism Loss for prompt optimization. We further construct $\ourdataset$, a diagnostic benchmark of 1{,}114 triplets with verified binary ground truth, grounded in 8 SDG error types validated by approximately 18{,}000 human annotations. $\method$ improves accuracy by 8.9pp on $\ourdataset$ and 10.62--15.98pp across the DreamBench++ dataset. These improvements generalize across diverse MLLM backbones and across all evaluated subject categories. Together, $\method$ and $\ourdataset$ establish comparison-aware evaluation as a practical, modular approach for benchmarking modern SDG models where conventional scoring metrics have saturated. We discuss limitations and future work in Appendix~\ref{sec:limitations}.

\paragraph{Limitations.} First, the verbalized probabilities used by the Judge Refinement Module are well-calibrated for Bradley-Terry ranking (ECE 0.061--0.108), with post-hoc methods such as Platt scaling available for further sharpening. Second, the $\mathcal{O}(N\log N)$ QuickSort procedure is a deliberate test-time cost for evaluator trustworthiness rather than overhead (\Sref{sec:cost}). \Sref{sec:limitations} provides full discussion.

\bibliographystyle{plainnat}
\bibliography{main}

@article{bradley1952rank,
  title={Rank analysis of incomplete block designs: I. the method of paired comparisons},
  author={Bradley, Ralph Allan and Terry, Milton E},
  journal={Biometrika},
  volume={39},
  number={3/4},
  pages={324--345},
  year={1952},
  publisher={JSTOR}
}

@book{cramer2004sage,
title={The {S}age Dictionary of Statistics: A Practical Resource for Students in the Social Sciences},
author={Cramer, Duncan and Howitt, Dennis Laurence},
year={2004},
publisher={Sage},
}

@inproceedings{caron2021emerging,
  title={Emerging properties in self-supervised vision transformers},
  author={Caron, Mathilde and Touvron, Hugo and Misra, Ishan and J{\'e}gou, Herv{\'e} and Mairal, Julien and Bojanowski, Piotr and Joulin, Armand},
  booktitle={Proceedings of the IEEE/CVF international conference on computer vision},
  pages={9650--9660},
  year={2021}
}

@article{lin2022teaching,
  title={Teaching models to express their uncertainty in words},
  author={Lin, Stephanie and Hilton, Jacob and Evans, Owain},
  journal={arXiv preprint arXiv:2205.14334},
  year={2022}
}

@inproceedings{tian-etal-2023-just,
    title = "Just Ask for Calibration: Strategies for Eliciting Calibrated Confidence Scores from Language Models Fine-Tuned with Human Feedback",
    author = "Tian, Katherine  and
      Mitchell, Eric  and
      Zhou, Allan  and
      Sharma, Archit  and
      Rafailov, Rafael  and
      Yao, Huaxiu  and
      Finn, Chelsea  and
      Manning, Christopher",
    booktitle = "Proceedings of the 2023 Conference on Empirical Methods in Natural Language Processing",
    year = "2023",
    publisher = "Association for Computational Linguistics",
    url = "https://aclanthology.org/2023.emnlp-main.330/",
    doi = "10.18653/v1/2023.emnlp-main.330",
}

@inproceedings{
xiong2024can,
title={Can {LLM}s Express Their Uncertainty? An Empirical Evaluation of Confidence Elicitation in {LLM}s},
author={Miao Xiong and Zhiyuan Hu and Xinyang Lu and YIFEI LI and Jie Fu and Junxian He and Bryan Hooi},
booktitle={The Twelfth International Conference on Learning Representations},
year={2024},
url={https://openreview.net/forum?id=gjeQKFxFpZ}
}

@article{yuksekgonul2025optimizing,
  title={Optimizing generative AI by backpropagating language model feedback},
  author={Yuksekgonul, Mert and Bianchi, Federico and Boen, Joseph and Liu, Sheng and Lu, Pan and Huang, Zhi and Guestrin, Carlos and Zou, James},
  journal={Nature},
  volume={639},
  number={8055},
  pages={609--616},
  year={2025},
  publisher={Nature Publishing Group}
}

@inproceedings{kordopatis2025ilias,
  title={Ilias: Instance-level image retrieval at scale},
  author={Kordopatis-Zilos, Giorgos and Stojni{\'c}, Vladan and Manko, Anna and Suma, Pavel and Ypsilantis, Nikolaos-Antonios and Efthymiadis, Nikos and Laskar, Zakaria and Matas, Jiri and Chum, Ondrej and Tolias, Giorgos},
  booktitle={Proceedings of the Computer Vision and Pattern Recognition Conference},
  pages={14777--14787},
  year={2025}
}

@inproceedings{rombach2022high,
  title={High-resolution image synthesis with latent diffusion models},
  author={Rombach, Robin and Blattmann, Andreas and Lorenz, Dominik and Esser, Patrick and Ommer, Bj{\"o}rn},
  booktitle={Proceedings of the IEEE/CVF conference on computer vision and pattern recognition},
  pages={10684--10695},
  year={2022}
}

@article{podell2023sdxl,
  title={{{SDXL}}: Improving latent diffusion models for high-resolution image synthesis},
  author={Podell, Dustin and English, Zion and Lacey, Kyle and Blattmann, Andreas and Dockhorn, Tim and M{\"u}ller, Jonas and Penna, Joe and Rombach, Robin},
  journal={arXiv preprint arXiv:2307.01952},
  year={2023}
}

@inproceedings{peebles2023scalable,
  title={Scalable diffusion models with transformers},
  author={Peebles, William and Xie, Saining},
  booktitle={Proceedings of the IEEE/CVF international conference on computer vision},
  pages={4195--4205},
  year={2023}
}

@inproceedings{kang2023scaling,
  title={Scaling up {{GANs}} for text-to-image synthesis},
  author={Kang, Minguk and Zhu, Jun-Yan and Zhang, Richard and Park, Jaesik and Shechtman, Eli and Paris, Sylvain and Park, Taesung},
  booktitle={Proceedings of the IEEE/CVF conference on computer vision and pattern recognition},
  pages={10124--10134},
  year={2023}
}

@inproceedings{zhu2023tryondiffusion,
  title={Tryondiffusion: A tale of two unets},
  author={Zhu, Luyang and Yang, Dawei and Zhu, Tyler and Reda, Fitsum and Chan, William and Saharia, Chitwan and Norouzi, Mohammad and Kemelmacher-Shlizerman, Ira},
  booktitle={Proceedings of the IEEE/CVF conference on computer vision and pattern recognition},
  pages={4606--4615},
  year={2023}
}

@inproceedings{geng2024visual,
  title={Visual anagrams: Generating multi-view optical illusions with diffusion models},
  author={Geng, Daniel and Park, Inbum and Owens, Andrew},
  booktitle={Proceedings of the IEEE/CVF Conference on Computer Vision and Pattern Recognition},
  pages={24154--24163},
  year={2024}
}

@inproceedings{avrahami2024chosen,
  title={The chosen one: Consistent characters in text-to-image diffusion models},
  author={Avrahami, Omri and Hertz, Amir and Vinker, Yael and Arar, Moab and Fruchter, Shlomi and Fried, Ohad and Cohen-Or, Daniel and Lischinski, Dani},
  booktitle={ACM SIGGRAPH 2024 conference papers},
  pages={1--12},
  year={2024}
}

@inproceedings{geng2025motion,
  title={Motion prompting: Controlling video generation with motion trajectories},
  author={Geng, Daniel and Herrmann, Charles and Hur, Junhwa and Cole, Forrester and Zhang, Serena and Pfaff, Tobias and Lopez-Guevara, Tatiana and Aytar, Yusuf and Rubinstein, Michael and Sun, Chen and others},
  booktitle={Proceedings of the Computer Vision and Pattern Recognition Conference},
  pages={1--12},
  year={2025}
}

@article{gal2022image,
  title={An image is worth one word: Personalizing text-to-image generation using textual inversion},
  author={Gal, Rinon and Alaluf, Yuval and Atzmon, Yuval and Patashnik, Or and Bermano, Amit H and Chechik, Gal and Cohen-Or, Daniel},
  journal={arXiv preprint arXiv:2208.01618},
  year={2022}
}

@article{chen2022re,
  title={Re-imagen: Retrieval-augmented text-to-image generator},
  author={Chen, Wenhu and Hu, Hexiang and Saharia, Chitwan and Cohen, William W},
  journal={arXiv preprint arXiv:2209.14491},
  year={2022}
}

@inproceedings{ruiz2023dreambooth,
  title={Dreambooth: Fine tuning text-to-image diffusion models for subject-driven generation},
  author={Ruiz, Nataniel and Li, Yuanzhen and Jampani, Varun and Pritch, Yael and Rubinstein, Michael and Aberman, Kfir},
  booktitle={Proceedings of the IEEE/CVF conference on computer vision and pattern recognition},
  pages={22500--22510},
  year={2023}
}

@article{li2023blip,
  title={Blip-diffusion: Pre-trained subject representation for controllable text-to-image generation and editing},
  author={Li, Dongxu and Li, Junnan and Hoi, Steven},
  journal={Advances in Neural Information Processing Systems},
  volume={36},
  pages={30146--30166},
  year={2023}
}

@article{chen2023subject,
  title={Subject-driven text-to-image generation via apprenticeship learning},
  author={Chen, Wenhu and Hu, Hexiang and Li, Yandong and Ruiz, Nataniel and Jia, Xuhui and Chang, Ming-Wei and Cohen, William W},
  journal={Advances in Neural Information Processing Systems},
  volume={36},
  pages={30286--30305},
  year={2023}
}

@article{ye2023ip-adapter,
  title={{{IP-Adapter}}: Text Compatible Image Prompt Adapter for Text-to-Image Diffusion Models},
  author={Ye, Hu and Zhang, Jun and Liu, Sibo and Han, Xiao and Yang, Wei},
  journal={arXiv preprint arxiv:2308.06721},
  year={2023}
}

@article{razzhigaev2023kandinsky,
  title={Kandinsky: an improved text-to-image synthesis with image prior and latent diffusion},
  author={Razzhigaev, Anton and Shakhmatov, Arseniy and Maltseva, Anastasia and Arkhipkin, Vladimir and Pavlov, Igor and Ryabov, Ilya and Kuts, Angelina and Panchenko, Alexander and Kuznetsov, Andrey and Dimitrov, Denis},
  journal={arXiv preprint arXiv:2310.03502},
  year={2023}
}

@inproceedings{kumari2023multi,
  title={Multi-concept customization of text-to-image diffusion},
  author={Kumari, Nupur and Zhang, Bingliang and Zhang, Richard and Shechtman, Eli and Zhu, Jun-Yan},
  booktitle={Proceedings of the IEEE/CVF conference on computer vision and pattern recognition},
  pages={1931--1941},
  year={2023}
}

@article{gal2023encoder,
  title={Encoder-based domain tuning for fast personalization of text-to-image models},
  author={Gal, Rinon and Arar, Moab and Atzmon, Yuval and Bermano, Amit H and Chechik, Gal and Cohen-Or, Daniel},
  journal={ACM Transactions on Graphics (TOG)},
  volume={42},
  number={4},
  pages={1--13},
  year={2023},
  publisher={ACM New York, NY, USA}
}

@article{chen2023disenbooth,
  title={Disenbooth: Identity-preserving disentangled tuning for subject-driven text-to-image generation},
  author={Chen, Hong and Zhang, Yipeng and Wu, Simin and Wang, Xin and Duan, Xuguang and Zhou, Yuwei and Zhu, Wenwu},
  journal={arXiv preprint arXiv:2305.03374},
  year={2023}
}

@inproceedings{wei2023elite,
  title={Elite: Encoding visual concepts into textual embeddings for customized text-to-image generation},
  author={Wei, Yuxiang and Zhang, Yabo and Ji, Zhilong and Bai, Jinfeng and Zhang, Lei and Zuo, Wangmeng},
  booktitle={Proceedings of the IEEE/CVF International Conference on Computer Vision},
  pages={15943--15953},
  year={2023}
}

@inproceedings{chan2024improving,
  title={Improving subject-driven image synthesis with subject-agnostic guidance},
  author={Chan, Kelvin CK and Zhao, Yang and Jia, Xuhui and Yang, Ming-Hsuan and Wang, Huisheng},
  booktitle={Proceedings of the IEEE/CVF Conference on Computer Vision and Pattern Recognition},
  pages={6733--6742},
  year={2024}
}

@article{miao2024subject,
  title={Subject-driven text-to-image generation via preference-based reinforcement learning},
  author={Miao, Yanting and Loh, William and Kothawade, Suraj and Poupart, Pascal and Rashwan, Abdullah and Li, Yeqing},
  journal={Advances in Neural Information Processing Systems},
  volume={37},
  pages={123563--123591},
  year={2024}
}

@inproceedings{ma2024subject,
  title={Subject-diffusion: Open domain personalized text-to-image generation without test-time fine-tuning},
  author={Ma, Jian and Liang, Junhao and Chen, Chen and Lu, Haonan},
  booktitle={ACM SIGGRAPH 2024 Conference Papers},
  pages={1--12},
  year={2024}
}

@inproceedings{zhang2024ssr,
  title={Ssr-encoder: Encoding selective subject representation for subject-driven generation},
  author={Zhang, Yuxuan and Song, Yiren and Liu, Jiaming and Wang, Rui and Yu, Jinpeng and Tang, Hao and Li, Huaxia and Tang, Xu and Hu, Yao and Pan, Han and others},
  booktitle={Proceedings of the IEEE/CVF Conference on Computer Vision and Pattern Recognition},
  pages={8069--8078},
  year={2024}
}

@inproceedings{winter2025objectmate,
  title={Objectmate: A recurrence prior for object insertion and subject-driven generation},
  author={Winter, Daniel and Shul, Asaf and Cohen, Matan and Berman, Dana and Pritch, Yael and Rav-Acha, Alex and Hoshen, Yedid},
  booktitle={Proceedings of the IEEE/CVF International Conference on Computer Vision},
  pages={16281--16291},
  year={2025}
}

@article{wu2025qwen,
  title={Qwen-image technical report},
  author={Wu, Chenfei and Li, Jiahao and Zhou, Jingren and Lin, Junyang and Gao, Kaiyuan and Yan, Kun and Yin, Sheng-ming and Bai, Shuai and Xu, Xiao and Chen, Yilei and others},
  journal={arXiv preprint arXiv:2508.02324},
  year={2025}
}

@article{labs2025flux,
  title={{{FLUX. 1 Kontext}}: Flow Matching for In-Context Image Generation and Editing in Latent Space},
  author={{{Black Forest Labs}} and Batifol, Stephen and Blattmann, Andreas and Boesel, Frederic and Consul, Saksham and Diagne, Cyril and Dockhorn, Tim and English, Jack and English, Zion and Esser, Patrick and others},
  journal={arXiv preprint arXiv:2506.15742},
  year={2025}
}

@inproceedings{han2018viton,
  title={Viton: An image-based virtual try-on network},
  author={Han, Xintong and Wu, Zuxuan and Wu, Zhe and Yu, Ruichi and Davis, Larry S},
  booktitle={Proceedings of the IEEE conference on computer vision and pattern recognition},
  pages={7543--7552},
  year={2018}
}

@inproceedings{chan2019everybody,
  title={Everybody dance now},
  author={Chan, Caroline and Ginosar, Shiry and Zhou, Tinghui and Efros, Alexei A},
  booktitle={Proceedings of the IEEE/CVF international conference on computer vision},
  pages={5933--5942},
  year={2019}
}

@inproceedings{rahman2023make,
  title={Make-a-story: Visual memory conditioned consistent story generation},
  author={Rahman, Tanzila and Lee, Hsin-Ying and Ren, Jian and Tulyakov, Sergey and Mahajan, Shweta and Sigal, Leonid},
  booktitle={Proceedings of the IEEE/CVF conference on computer vision and pattern recognition},
  pages={2493--2502},
  year={2023}
}

@inproceedings{ding2023diffusionrig,
  title={Diffusionrig: Learning personalized priors for facial appearance editing},
  author={Ding, Zheng and Zhang, Xuaner and Xia, Zhihao and Jebe, Lars and Tu, Zhuowen and Zhang, Xiuming},
  booktitle={Proceedings of the IEEE/CVF conference on computer vision and pattern recognition},
  pages={12736--12746},
  year={2023}
}

@article{salimans2016improved,
  title={Improved techniques for training {{GANs}}},
  author={Salimans, Tim and Goodfellow, Ian and Zaremba, Wojciech and Cheung, Vicki and Radford, Alec and Chen, Xi},
  journal={Advances in neural information processing systems},
  volume={29},
  year={2016}
}

@article{heusel2017gans,
  title={{{GANs}} trained by a two time-scale update rule converge to a local nash equilibrium},
  author={Heusel, Martin and Ramsauer, Hubert and Unterthiner, Thomas and Nessler, Bernhard and Hochreiter, Sepp},
  journal={Advances in neural information processing systems},
  volume={30},
  year={2017}
}

@article{Qwen3-VL,
      title={{{Qwen3-VL}} Technical Report}, 
      author={Shuai Bai and Yuxuan Cai and Ruizhe Chen and Keqin Chen and Xionghui Chen and Zesen Cheng and Lianghao Deng and Wei Ding and Chang Gao and Chunjiang Ge and Wenbin Ge and Zhifang Guo and Qidong Huang and Jie Huang and Fei Huang and Binyuan Hui and Shutong Jiang and Zhaohai Li and Mingsheng Li and Mei Li and Kaixin Li and Zicheng Lin and Junyang Lin and Xuejing Liu and Jiawei Liu and Chenglong Liu and Yang Liu and Dayiheng Liu and Shixuan Liu and Dunjie Lu and Ruilin Luo and Chenxu Lv and Rui Men and Lingchen Meng and Xuancheng Ren and Xingzhang Ren and Sibo Song and Yuchong Sun and Jun Tang and Jianhong Tu and Jianqiang Wan and Peng Wang and Pengfei Wang and Qiuyue Wang and Yuxuan Wang and Tianbao Xie and Yiheng Xu and Haiyang Xu and Jin Xu and Zhibo Yang and Mingkun Yang and Jianxin Yang and An Yang and Bowen Yu and Fei Zhang and Hang Zhang and Xi Zhang and Bo Zheng and Humen Zhong and Jingren Zhou and Fan Zhou and Jing Zhou and Yuanzhi Zhu and Ke Zhu},
	  journal={arXiv preprint arXiv:2511.21631},
      year={2025}
}

@article{Qwen2.5-VL,
  title={{{Qwen2.5-VL}} Technical Report},
  author={Bai, Shuai and Chen, Keqin and Liu, Xuejing and Wang, Jialin and Ge, Wenbin and Song, Sibo and Dang, Kai and Wang, Peng and Wang, Shijie and Tang, Jun and Zhong, Humen and Zhu, Yuanzhi and Yang, Mingkun and Li, Zhaohai and Wan, Jianqiang and Wang, Pengfei and Ding, Wei and Fu, Zheren and Xu, Yiheng and Ye, Jiabo and Zhang, Xi and Xie, Tianbao and Cheng, Zesen and Zhang, Hang and Yang, Zhibo and Xu, Haiyang and Lin, Junyang},
  journal={arXiv preprint arXiv:2502.13923},
  year={2025}
}

@article{Qwen2-VL,
  title={Qwen2-VL: Enhancing Vision-Language Model's Perception of the World at Any Resolution},
  author={Wang, Peng and Bai, Shuai and Tan, Sinan and Wang, Shijie and Fan, Zhihao and Bai, Jinze and Chen, Keqin and Liu, Xuejing and Wang, Jialin and Ge, Wenbin and Fan, Yang and Dang, Kai and Du, Mengfei and Ren, Xuancheng and Men, Rui and Liu, Dayiheng and Zhou, Chang and Zhou, Jingren and Lin, Junyang},
  journal={arXiv preprint arXiv:2409.12191},
  year={2024}
}

@article{Qwen-VL,
  title={{{Qwen-VL}}: A Versatile Vision-Language Model for Understanding, Localization, Text Reading, and Beyond},
  author={Bai, Jinze and Bai, Shuai and Yang, Shusheng and Wang, Shijie and Tan, Sinan and Wang, Peng and Lin, Junyang and Zhou, Chang and Zhou, Jingren},
  journal={arXiv preprint arXiv:2308.12966},
  year={2023}
}

@article{achiam2023gpt,
  title={{{GPT-4}} technical report},
  author={Achiam, Josh and Adler, Steven and Agarwal, Sandhini and Ahmad, Lama and Akkaya, Ilge and Aleman, Florencia Leoni and Almeida, Diogo and Altenschmidt, Janko and Altman, Sam and Anadkat, Shyamal and others},
  journal={arXiv preprint arXiv:2303.08774},
  year={2023}
}

@article{liu2023visual,
  title={Visual instruction tuning},
  author={Liu, Haotian and Li, Chunyuan and Wu, Qingyang and Lee, Yong Jae},
  journal={Advances in neural information processing systems},
  volume={36},
  pages={34892--34916},
  year={2023}
}

@article{team2025gemma,
  title={Gemma 3 technical report},
  author={{{Gemma Team}} and Kamath, Aishwarya and Ferret, Johan and Pathak, Shreya and Vieillard, Nino and Merhej, Ramona and Perrin, Sarah and Matejovicova, Tatiana and Ram{\'e}, Alexandre and Rivi{\`e}re, Morgane and others},
  journal={arXiv preprint arXiv:2503.19786},
  year={2025}
}

@article{comanici2025gemini,
  title={Gemini 2.5: Pushing the frontier with advanced reasoning, multimodality, long context, and next generation agentic capabilities},
  author={Comanici, Gheorghe and Bieber, Eric and Schaekermann, Mike and Pasupat, Ice and Sachdeva, Noveen and Dhillon, Inderjit and Blistein, Marcel and Ram, Ori and Zhang, Dan and Rosen, Evan and others},
  journal={arXiv preprint arXiv:2507.06261},
  year={2025}
}

@inproceedings{radford2021learning,
  title={Learning transferable visual models from natural language supervision},
  author={Radford, Alec and Kim, Jong Wook and Hallacy, Chris and Ramesh, Aditya and Goh, Gabriel and Agarwal, Sandhini and Sastry, Girish and Askell, Amanda and Mishkin, Pamela and Clark, Jack and others},
  booktitle={International conference on machine learning},
  pages={8748--8763},
  year={2021},
  organization={PmLR}
}

@inproceedings{hessel2021clipscore,
  title={Clipscore: A reference-free evaluation metric for image captioning},
  author={Hessel, Jack and Holtzman, Ari and Forbes, Maxwell and Le Bras, Ronan and Choi, Yejin},
  booktitle={Proceedings of the 2021 conference on empirical methods in natural language processing},
  pages={7514--7528},
  year={2021}
}

@inproceedings{hu2023tifa,
  title={Tifa: Accurate and interpretable text-to-image faithfulness evaluation with question answering},
  author={Hu, Yushi and Liu, Benlin and Kasai, Jungo and Wang, Yizhong and Ostendorf, Mari and Krishna, Ranjay and Smith, Noah A},
  booktitle={Proceedings of the IEEE/CVF International Conference on Computer Vision},
  pages={20406--20417},
  year={2023}
}

@article{oquab2023dinov2,
  title={{{DINOv2}}: Learning robust visual features without supervision},
  author={Oquab, Maxime and Darcet, Timoth{\'e}e and Moutakanni, Th{\'e}o and Vo, Huy and Szafraniec, Marc and Khalidov, Vasil and Fernandez, Pierre and Haziza, Daniel and Massa, Francisco and El-Nouby, Alaaeldin and others},
  journal={arXiv preprint arXiv:2304.07193},
  year={2023}
}

@inproceedings{peng2024dreambench,
    author={Yuang Peng and Yuxin Cui and Haomiao Tang and Zekun Qi and Runpei Dong and Jing Bai and Chunrui Han and Zheng Ge and Xiangyu Zhang and Shu-Tao Xia},
    title={DreamBench++: A Human-Aligned Benchmark for Personalized Image Generation},
    booktitle={The Thirteenth International Conference on Learning Representations},
    year={2025},
}

@misc{he2025videoscore2thinkscoregenerative,
      title={VideoScore2: Think before You Score in Generative Video Evaluation}, 
      author={Xuan He and Dongfu Jiang and Ping Nie and Minghao Liu and Zhengxuan Jiang and Mingyi Su and Wentao Ma and Junru Lin and Chun Ye and Yi Lu and Keming Wu and Benjamin Schneider and Quy Duc Do and Zhuofeng Li and Yiming Jia and Yuxuan Zhang and Guo Cheng and Haozhe Wang and Wangchunshu Zhou and Qunshu Lin and Yuanxing Zhang and Ge Zhang and Wenhao Huang and Wenhu Chen},
      year={2025},
      eprint={2509.22799},
      archivePrefix={arXiv},
      primaryClass={cs.CV},
}

@article{simeoni2025dinov3,
  title={{{DINOv3}}},
  author={Sim{\'e}oni, Oriane and Vo, Huy V and Seitzer, Maximilian and Baldassarre, Federico and Oquab, Maxime and Jose, Cijo and Khalidov, Vasil and Szafraniec, Marc and Yi, Seungeun and Ramamonjisoa, Micha{\"e}l and others},
  journal={arXiv preprint arXiv:2508.10104},
  year={2025}
}

@InProceedings{Huang_2025_ICCV,
    author    = {Huang, Haiwen and Chen, Anpei and Havrylov, Volodymyr and Geiger, Andreas and Zhang, Dan},
    title     = {LoftUp: Learning a Coordinate-Based Feature Upsampler for Vision Foundation Models},
    booktitle = {Proceedings of the IEEE/CVF International Conference on Computer Vision (ICCV)},
    month     = {October},
    year      = {2025},
    pages     = {9913-9923}
}

@inproceedings{chen2016overcoming,
  title={Overcoming calibration problems in pattern labeling with pairwise ratings: application to personality traits},
  author={Chen, Baiyu and Escalera, Sergio and Guyon, Isabelle and Ponce-L{\'o}pez, V{\'\i}ctor and Shah, Nihar and Oliu Sim{\'o}n, Marc},
  booktitle={European Conference on Computer Vision},
  pages={419--432},
  year={2016},
  organization={Springer}
}

@article{shiri2023comprehensive,
  title={A comprehensive overview and comparative analysis on deep learning models: {{CNN, RNN, LSTM, GRU}}},
  author={Shiri, Farhad Mortezapour and Perumal, Thinagaran and Mustapha, Norwati and Mohamed, Raihani},
  journal={arXiv preprint arXiv:2305.17473},
  year={2023}
}

@inproceedings{dunlap2024describing,
  title={Describing differences in image sets with natural language},
  author={Dunlap, Lisa and Zhang, Yuhui and Wang, Xiaohan and Zhong, Ruiqi and Darrell, Trevor and Steinhardt, Jacob and Gonzalez, Joseph E and Yeung-Levy, Serena},
  booktitle={Proceedings of the IEEE/CVF Conference on Computer Vision and Pattern Recognition},
  pages={24199--24208},
  year={2024}
}

@article{jiang2024genai,
  title={Genai arena: An open evaluation platform for generative models},
  author={Jiang, Dongfu and Ku, Max and Li, Tianle and Ni, Yuansheng and Sun, Shizhuo and Fan, Rongqi and Chen, Wenhu},
  journal={Advances in Neural Information Processing Systems},
  volume={37},
  pages={79889--79908},
  year={2024}
}

@article{xiao2024verbalized,
  title={Verbalized machine learning: Revisiting machine learning with language models},
  author={Xiao, Tim Z and Bamler, Robert and Sch{\"o}lkopf, Bernhard and Liu, Weiyang},
  journal={arXiv preprint arXiv:2406.04344},
  year={2024}
}

@article{romera2024mathematical,
  title={Mathematical discoveries from program search with large language models},
  author={Romera-Paredes, Bernardino and Barekatain, Mohammadamin and Novikov, Alexander and Balog, Matej and Kumar, M Pawan and Dupont, Emilien and Ruiz, Francisco JR and Ellenberg, Jordan S and Wang, Pengming and Fawzi, Omar and others},
  journal={Nature},
  volume={625},
  number={7995},
  pages={468--475},
  year={2024},
  publisher={Nature Publishing Group UK London}
}

@inproceedings{khattab2024dspy,
  title={{{DSPy}}: Compiling Declarative Language Model Calls into Self-Improving Pipelines},
  author={Khattab, Omar and Singhvi, Arnav and Maheshwari, Paridhi and Zhang, Zhiyuan and Santhanam, Keshav and Vardhamanan, Sri and Haq, Saiful and Sharma, Ashutosh and Joshi, Thomas T. and Moazam, Hanna and Miller, Heather and Zaharia, Matei and Potts, Christopher},
  booktitle={The Twelfth International Conference on Learning Representations},
  year={2024}
}

@inproceedings{liu-etal-2025-data-language,
    title = "Data or Language Supervision: What Makes {CLIP} Better than {DINO}?",
    author = "Liu, Yiming  and
      Zhang, Yuhui  and
      Ghosh, Dhruba  and
      Schmidt, Ludwig  and
      Yeung-Levy, Serena",
    editor = "Christodoulopoulos, Christos  and
      Chakraborty, Tanmoy  and
      Rose, Carolyn  and
      Peng, Violet",
    booktitle = "Findings of the Association for Computational Linguistics: EMNLP 2025",
    month = nov,
    year = "2025",
    address = "Suzhou, China",
    publisher = "Association for Computational Linguistics",
    url = "https://aclanthology.org/2025.findings-emnlp.98/",
    doi = "10.18653/v1/2025.findings-emnlp.98",
    pages = "1868--1874",
    ISBN = "979-8-89176-335-7"
}

@inproceedings{wu2024q,
  title={Q-bench: A benchmark for general-purpose foundation models on low-level vision},
  author={Wu, Haoning and Zhang, Zicheng and Zhang, Erli and Chen, Chaofeng and Liao, Liang and Wang, Annan and Li, Chunyi and Sun, Wenxiu and Yan, Qiong and Zhai, Guangtao and others},
  booktitle={International Conference on Learning Representations},
  volume={2024},
  pages={12547--12573},
  year={2024}
}

\newpage
\appendix

\begin{tcolorbox}
\section*{Contents}
\textbf{A. Automatic prompt optimization}\\
\textbf{B. Dataset construction pipeline for $\ourdataset$}\\
\textbf{C. Baseline details}\\
\textbf{D. Prompts}\\
\textbf{E. Additional Experiments}\\
\textbf{F. Licenses of external assets}\\
\textbf{G. Limitations and future work}
\end{tcolorbox}

    
    
        

\begin{algorithm}[h!]
  \caption{$\method$ (Images $\ge2$, $\mathcal{O}(N\log N)$)}
  \label{alg:ours}
  \begin{algorithmic}[1]
    \STATE {\bfseries Input:} Reference image $X_R$ and SDG images $\{X_i\}_{i=1}^{i=N}$
    \STATE {\bfseries Output:} Scores, $\{y_i\}_{i=1}^{i=N}$.
    
    \STATE
    \STATE \textbf{Step 1. Assign initial scores}
    \STATE \quad $y_i \leftarrow \text{MLLM-as-a-Judge}(X_i | X_R)$ for all $i$
    
    \STATE
    \STATE \textbf{Step 2. Comparative Analysis}
    \STATE \quad Define $\text{Comp}\bigl((X_j, y_j), (X_k, y_k)\bigr)$:
    \STATE \quad\quad \textbf{if} $y_j \neq y_k$ \textbf{return} $\mathbf{1}(y_j > y_k)$
    \STATE \quad\quad \textbf{else return} $\text{ComparativeAnalysis}(X_j, X_k|X_R)$
    \STATE \quad $\{(X_i, y_i)\}_{i=1}^{N} \leftarrow \text{QuickSort}(\{(X_i, y_i)\}_{i=1}^{N}, \text{Comp})$
    \STATE
    
    \STATE \textbf{Step 3. Judge Refinement}
        \STATE \quad \camready{\textbf{for} each group $G=(X_{G,1},\dots,X_{G,|G|})$ of images sharing the same initial score $s$, in the order of Step 2, \textbf{do}}
            \STATE \quad\quad \camready{\textbf{for} $i = 2$ \textbf{to} $|G|$ \textbf{do}}
                \STATE \quad\quad\quad \camready{$P_i \leftarrow \text{JudgeRefinement}\left(X_{G,i-1}, X_{G,i}|X_R\right)$}
                \STATE \quad\quad\quad \camready{$\Delta y_i \leftarrow \ln \left(\frac{1-P_i}{P_i}\right)$}
            \STATE \quad\quad \camready{\textbf{end for}}
            \STATE \quad\quad \camready{Rescale $\{\Delta y_i\}$ to stay within one score level (\Sref{sec:method:compjudge})}
            \STATE \quad\quad \camready{$y_{G,1} \leftarrow s$, and $y_{G,i} \leftarrow y_{G,i-1} + \Delta y_i$ for $i = 2,\dots,|G|$}
        \STATE \quad \camready{\textbf{end for}}
        
    \STATE \textbf{Return} $\{y_i\}_{i=1}^{i=N}$.
  \end{algorithmic}
\end{algorithm}

\section{Automatic prompt optimization}\label{sec:prompt_optimization}

Automatic prompt optimization (APO) searches for prompts that maximize task performance while keeping model parameters fixed~\citep{yuksekgonul2025optimizing, xiao2024verbalized, romera2024mathematical, khattab2024dspy}. The premise is that strong frozen models already encode the relevant capabilities, and the limiting factor is which instruction surfaces them; APO turns prompt design from manual engineering into a systematic search. Because optimization touches only the prompt, the resulting evaluator inherits the underlying MLLM's pretraining-scale generalization: the prompt is fit to the task structure of comparative subject-identity judgment rather than to specific training triplets, so it transfers across unseen SDG architectures, subject categories, and input distributions (verified empirically in \Sref{sec:exp:general} and \Sref{sec:transferability}).

We adopt TextGrad~\citep{yuksekgonul2025optimizing}, which casts prompt optimization as a textual analog of the standard training loop: a forward pass produces a prediction, a textual loss judges the prediction against ground truth, textual gradients (natural-language critiques) propagate backward, and an optimizer LLM rewrites the prompt accordingly. The crux is that gradients are no longer numerical, so the shape and informativeness of the loss feedback determines the quality of every subsequent update. Loss design therefore plays the same role for APO that it plays in deep learning, and naively reusing a binary correctness signal under-utilizes the very mechanism TextGrad exposes.
  
\subsection{Prompt optimization with Criticism Loss}

\textbf{Naive loss is insufficient.} A direct application of TextGrad to our comparative-analysis task feeds only the prediction and ground-truth label to the loss, and the resulting textual feedback collapses to a binary correct / incorrect signal. In our early experiments this signal yielded unactionable gradients and stalled optimization, because the gradient cannot localize why the judge erred on a particular triplet and leaves the optimizer LLM no clear direction for rewriting the prompt.

\begin{algorithm}[h]
  \caption{Prompt Optimization with TextGrad and Criticism Loss}
  \label{alg:prompt}
  \begin{algorithmic}[1]
    \STATE {\bfseries Input:} Dataset $\calD$ (\Sref{sec:dataset}), prompt $p$
    \STATE {\bfseries Output:} Optimized prompt $p$

    \FOR{iteration $i = 1$ to $N$}
        \STATE Sample batch $(X_A, X_B, X_R, b) \sim \mathcal{D}$
        \STATE $\hat{b} \leftarrow \text{ComparativeAnalysis}(p, X_A, X_B, X_R)$
        \STATE $\mathcal{L} \leftarrow \text{CriticismLoss}(X_A, X_B, X_R, b, \hat{b})$
        \STATE $\mathcal{L}.\text{backward}()$
        \STATE $p \leftarrow \text{Optimizer}_{\text{MLLM}}.\text{step}(p)$
    \ENDFOR

   \STATE \textbf{Return} $p$
  \end{algorithmic}
\end{algorithm}

\begin{figure}[t]
    \centering
    \includegraphics[width=1.0\linewidth]{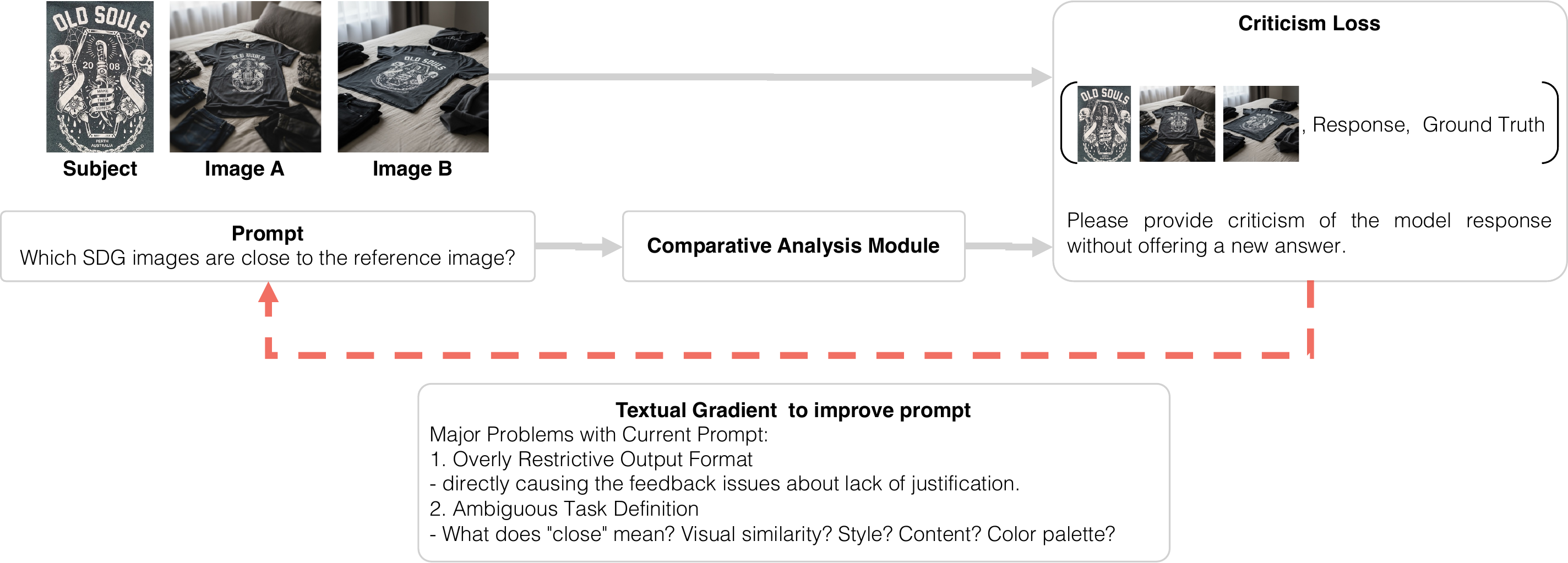}
    \caption{Prompt optimization pipeline. We optimize the prompt of the comparative analysis module. We propose a criticism loss that takes image triplets, the response of the comparative module, and the ground-truth. The criticism loss generates criticism about why the comparative analysis module produces the wrong response. In response to criticism, MLLM generates textual gradients to improve the prompt. }
    \label{fig:textgrad}
\end{figure}

\textbf{Criticism Loss.} We therefore design a specialized loss, the \textit{Criticism Loss}, that additionally exposes the input triplet $(X_R, X_A, X_B)$ to the loss-computing MLLM (\Fref{fig:textgrad}). With access to the visual context that produced the wrong decision, the MLLM generates a criticism, a natural-language explanation of which subject attribute was misjudged and why the prediction diverged from ground truth. The criticism then serves as a rich textual gradient pointing to specific failure modes such as ambiguous task definition, overly restrictive output format, or missing reasoning instructions, rather than a generic ``the answer was wrong'' signal. The full pipeline (\Fref{fig:textgrad}, Algorithm~\ref{alg:prompt}) follows TextGrad's standard four steps with our criticism-aware loss in place of the standard textual loss, and the optimizer LLM rewrites the comparative-analysis prompt using this gradient at every iteration.

\textbf{Setup.} Following Algorithm~\ref{alg:prompt}, we optimize the comparative-analysis prompt on a small training subset disjoint from the test datasets — 36 mis-predicted triplets for optimization and 20 for validation, selecting the prompt with the highest validation accuracy. Order-change augmentation is applied during optimization to ensure robustness to image ordering. Claude 3.7 serves as both the optimizer and inference MLLM. The resulting prompt is the one used throughout \Sref{sec:exp:general}–\Sref{sec:exp:calibration}, and its effectiveness is validated in \Tref{tab:genai}.

\begin{wraptable}{r}{0.5\linewidth}
    \centering
    \caption{\camready{Length-regularized variants of Criticism Loss (Claude 3.7).}}
    \label{tab:loss_ablation}
    \begin{tabular}{l c}
    \toprule
        Loss & Accuracy \\ \midrule
        original & 88.91 \\
        original + LP & 84.15\\
        original + LP + LR & 82.76 \\
    \bottomrule
    \end{tabular}
\end{wraptable}
\textbf{Length-regularized variants.} We further investigate two regularization losses that target deployment cost: Length of Prompt (LP), which constrains prompt length to reduce input-token cost, and Length of Response (LR), which shortens outputs to cut inference latency. \Tref{tab:loss_ablation} reports the ablation. The unregularized Criticism Loss yields the highest accuracy, and adding LP or LP+LR trades 4–6 accuracy points for shorter prompts and responses; both regularized variants still outperform every embedding-based and prior MLLM-as-a-Judge baseline.

\begin{figure}[t]
    \centering
    \includegraphics[width=1.0\linewidth]{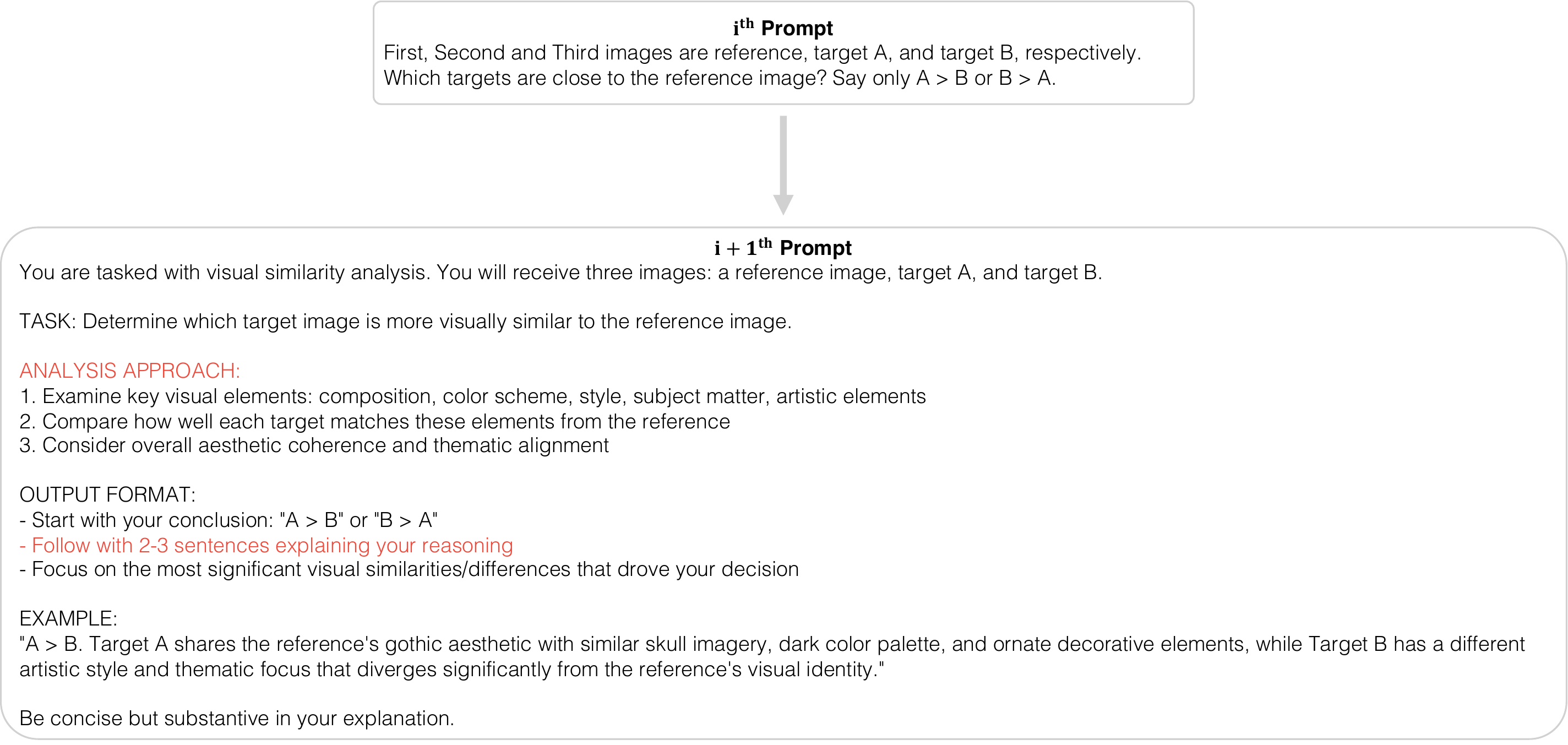}
    \caption{The example of the prompt optimization. The above prompt is the initial prompt used in the comparative analysis module. The textual gradient is shown in \Fref{fig:textgrad}: (1) overly restrictive output format and (2) ambiguous task definition. Reflecting this textual gradient, the optimized prompt includes the task definition and enables MLLM generate the output with its reasoning.}
    \label{fig:textgrad_sample}
\end{figure}

\begin{figure}[h]
    \centering
    \includegraphics[width=\linewidth]{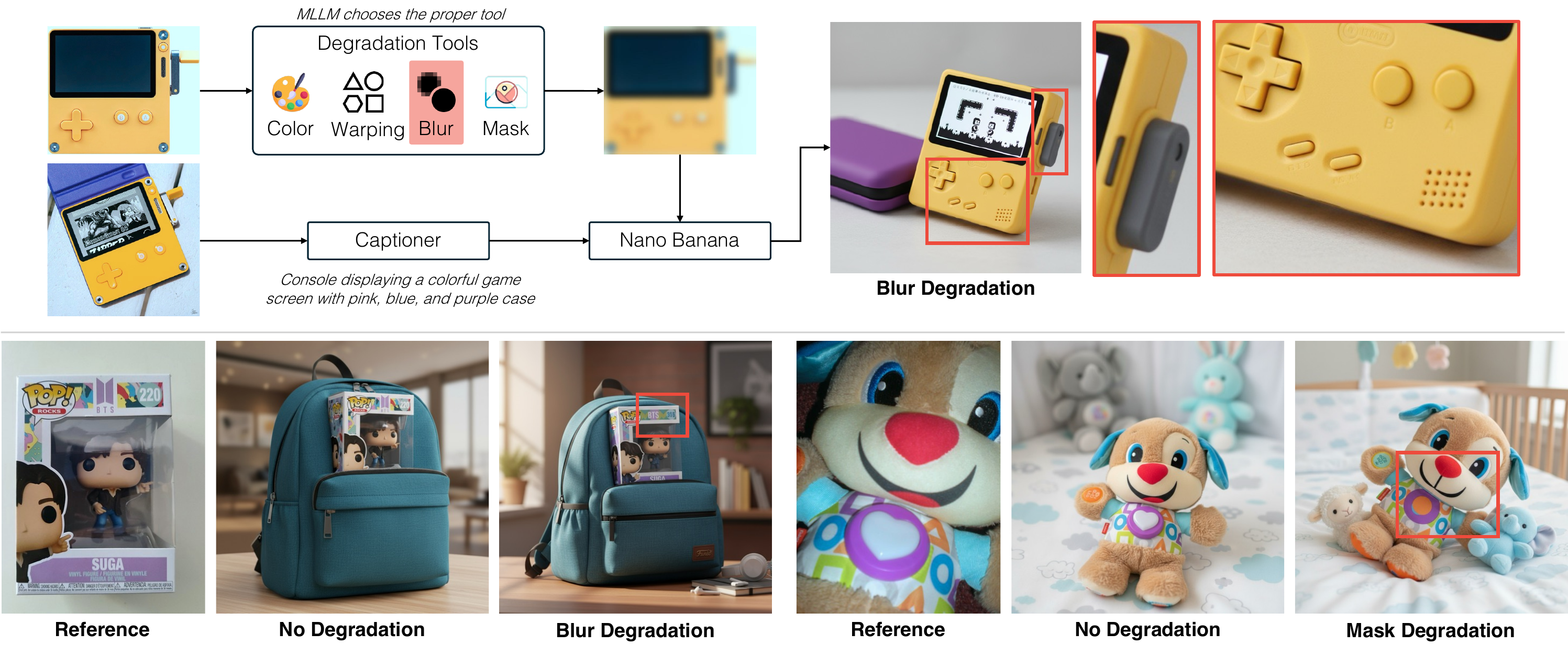}
    \caption{Dataset construction pipeline. Each triplet is constructed so that one image deliberately exhibits the targeted error type while the other does not, providing controlled positive/negative pairs for evaluator diagnostics. \textbf{Top} Our pipeline generates the triplets $\{X_R, X_A, X_B\}$ with the binary label that indicates which image is closer to the reference image $X_R$. For the error image, we apply degradation and use NanoBanana to reconstruct it. The regenerated image exhibits the targeted error type. For the image without error, we do not apply the degradation. \textbf{Bottom} Sample triplets.}
    \label{fig:dataset}
\end{figure}

\begin{figure}[t]
    \centering
    \begin{subfigure}[b]{0.95\linewidth}
        \centering
        \includegraphics[width=1.0\linewidth]{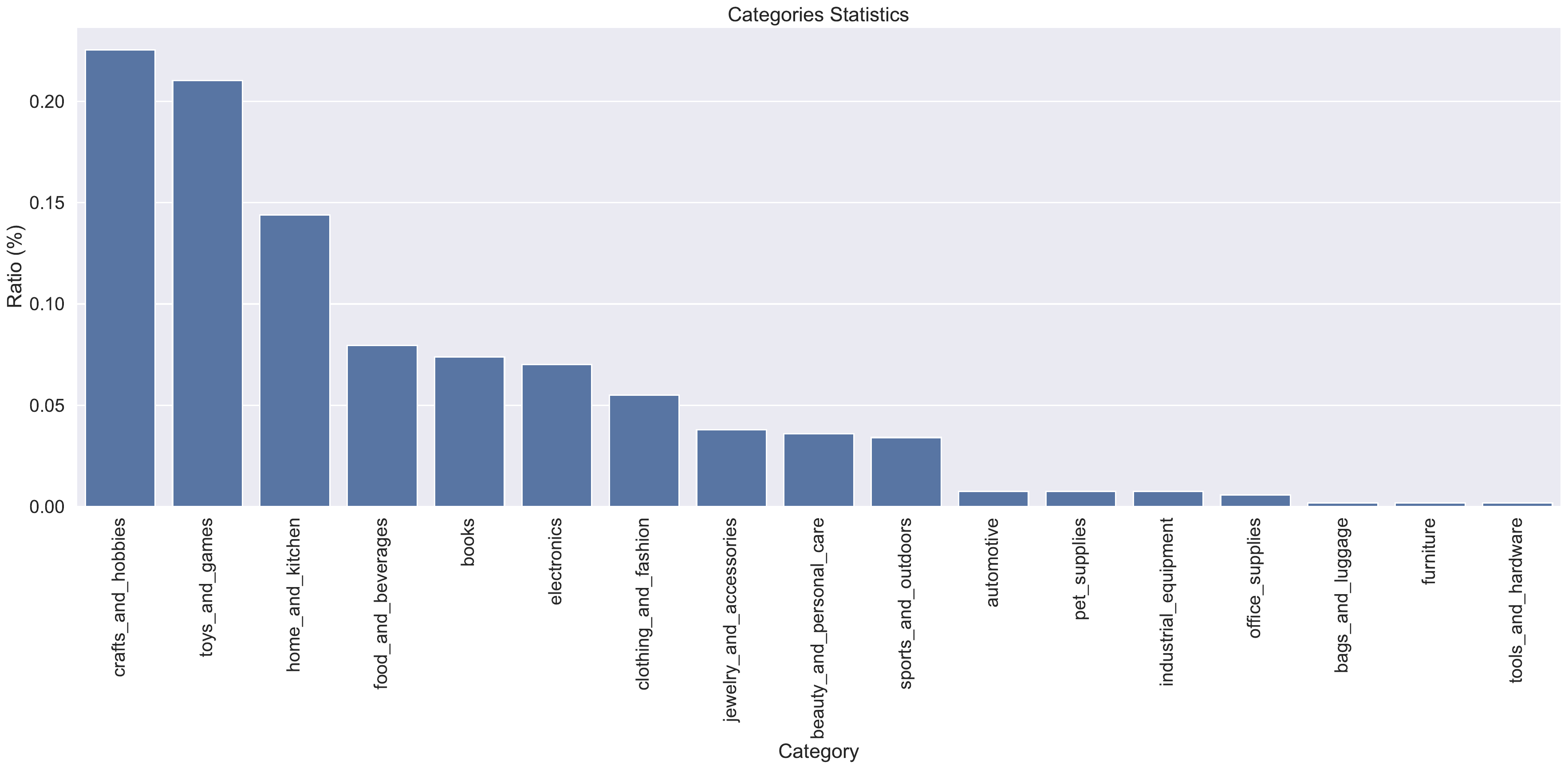}    
        \caption{Category statistics}\label{fig:category_stat}
    \end{subfigure}
    \begin{subfigure}[b]{0.45\linewidth}
        \centering
        \includegraphics[width=1.0\linewidth]{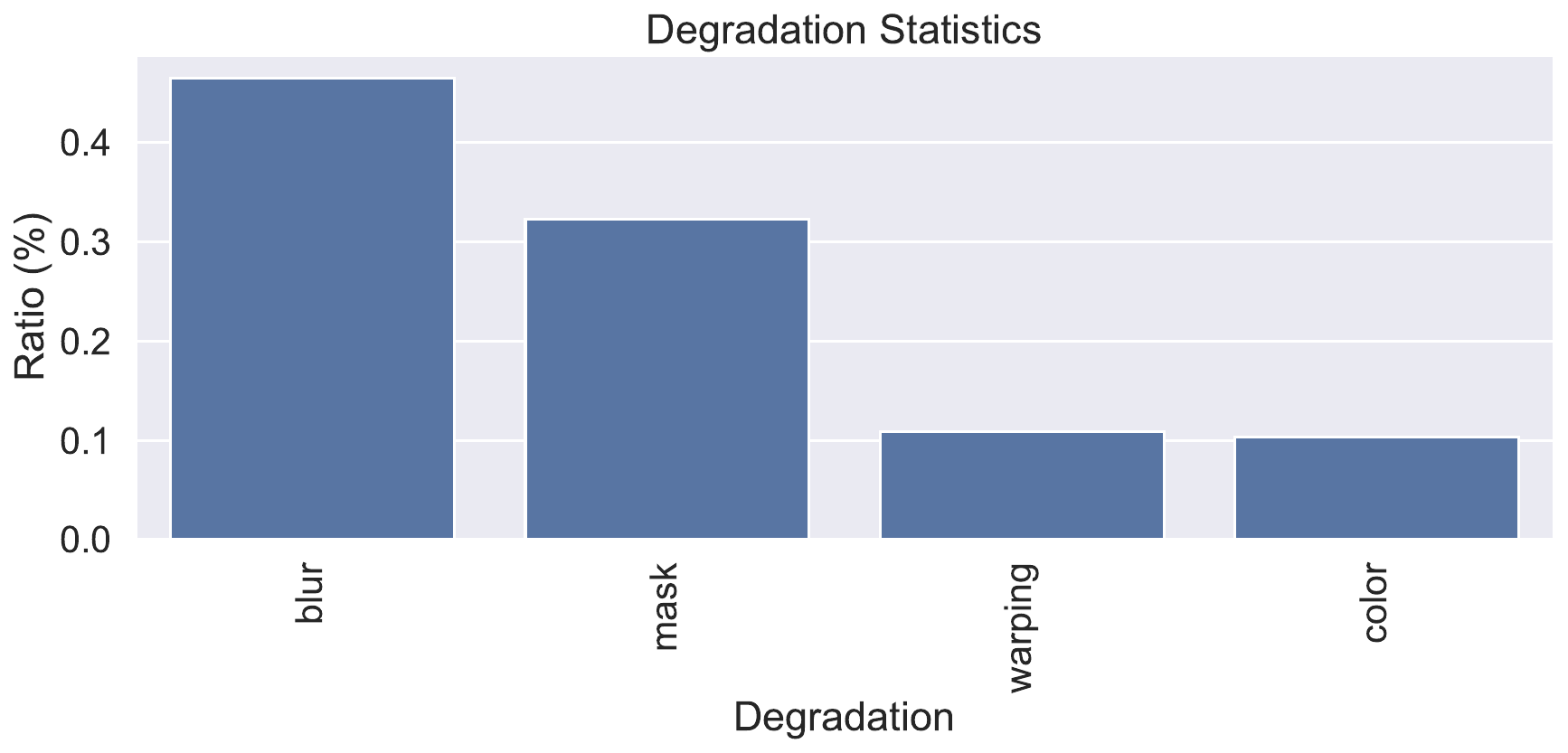}    
        \caption{Degradation statistics}\label{fig:degradation_stat}
    \end{subfigure}
    \caption{Data statistics.}
    \label{fig:data_stat}
\end{figure}

\section{Dataset construction pipeline for $\ourdataset$}\label{sec:data_pipeline}

\subsection{$\ourdataset$ pipeline}
As shown in \Fref{fig:dataset}, our dataset construction pipeline comprises four steps that combine MLLM-based control with a state-of-the-art SDG model (Nano Banana). The steps are:
\begin{enumerate}
    \item \textbf{Degradation:} Given the reference image $X_R$, MLLM determines the proper degradation type. For instance, MLLM does not select a shape distortion for clothes because they are non-rigid and their shapes are flexible.
    \item \textbf{Caption:} The MLLM extracts a caption from another image containing the same subject as the reference image. Conditioning the SDG model on this caption renders the same subject in a different context, isolating identity preservation from layout copying. ILIAS's instance-level diversity carries through to $\ourdataset$.
    \item \textbf{Subject Driven Generation:} We generate two images $X_A$ and $X_B$ with and without the degradation. The degraded image carries the targeted error and the non-degraded image is error-free. We assign the binary label $b \in \{A, B\}$ indicating which of $X_A, X_B$ is closer to $X_R$; by construction, the error-free image is the closer one.
    \item \textbf{Human Filtering:} We apply a strict consensus filter to discard ambiguous triplets, ensuring high-quality ground truth (see \Sref{sec:dataset}).
\end{enumerate}
The data source is the ILIAS dataset~\citep{kordopatis2025ilias}, an instance retrieval dataset comprising query and target images. Our dataset consists of 1,114 triplets, filtered from an initial pool of 3,992 through human annotation. We visualize the data distribution of the category and degradation in \Fref{fig:data_stat}.

\subsection{Degradation details}
We design four degradations that collectively mimic the failure modes characterized in \Sref{sec:mturk} (Tab.~\ref{tab:mturk_errors}). Color and Geometric Warping correspond directly to color and shape errors, respectively. Blur and Masking induce the remaining content-related and text-related errors. Specifically, applying either to the reference image makes it ambiguous, forcing the SDG model to restore the imperfect input, which often produces inserted content, missing content, or incorrect text rendering. The four degradations are implemented as follows:
\begin{itemize}
    \item \textbf{Color:} We modulate the hue component within the HSV color space. An intensity of $1.0$ corresponds to a shift to the complementary color. For our dataset, we uniformly sample the degradation intensity from the interval $[0.1, 0.2]$.
    \item \textbf{Geometric Warping:} We apply a Thin Plate Spline (TPS) transformation to the image. We utilize a $4\times4$ grid of control points ($16$ points in total). At the maximum intensity ($1.0$), the control points are perturbed by up to $10\%$ of the image dimensions. We sample the intensity from the range $[0.1, 0.4]$.
    \item \textbf{Gaussian Blur:} We apply a Gaussian filter to introduce blur. An intensity of $1.0$ corresponds to a standard deviation ($\sigma$) of $20.0$. We restrict the intensity to the range $[0.5, 1.0]$, which corresponds to $\sigma \in [10, 20]$.
    \item \textbf{Masking:} We apply random occlusion using a black mask. At an intensity of $1.0$, the mask covers up to $80\%$ of the image area. We sample the intensity between $0.4$ and $1.0$.
\end{itemize}

\subsection{MTurk validation of error categories}\label{sec:mturk}

The eight error categories were derived in our Stage 1 in-house analysis, where 30 internal evaluators (scientists, advisors, product managers, engineers, and UX designers) classified failures on 1{,}000 SDG outputs and consolidated recurring failure modes into eight fine-grained types. The MTurk study reported here is Stage 2: external workers apply this taxonomy via our MTurk template to outputs from two architecturally distinct generators (Nano Banana Pro and Flux 2), confirming that all eight categories arise with broadly similar per-category distributions.
  
To validate that the eight error categories form a stable taxonomy across SDG architectures, we conducted a large-scale MTurk study on two architecturally distinct generators, Nano Banana Pro and Flux 2. We sampled 1{,}498 products and generated SDG outputs with four prompts per product across both generators. Each sample was annotated by three MTurk workers, who selected the dominant error category from the eight types listed in Tab.~\ref{tab:mturk_errors}. A majority vote determined the consensus per sample, yielding approximately 18{,}000 total annotations ($1{,}498 \times 4 \times 3 = 17{,}976$). 
Workers were shown the reference image and the corresponding SDG output side-by-side, answering two questions. The first, \textit{Does the image accurately represent the product?}, offered four options (Yes, Somewhat with minor but recognizable differences, No with major differences, or No product shown). The second, \textit{What aspects are different?}, offered eight checkbox options for Shape, Color, Function/Usage, Text/Branding/Logo, Pattern, Texture/Material, Missing Content, and Other Content Error. 
MTurk workers were compensated for their annotations through the platform's standard payment mechanism.


Tab.~\ref{tab:mturk_errors} reports the per-category error rates for both models. All eight categories appear with non-zero frequency on both architectures, with broadly similar per-category distributions, indicating that the taxonomy generalizes beyond a single generator. Each category corresponds to one of $\ourdataset$'s four reference-degradation types, providing empirical justification for our test set design.

\begin{table}[t]
    \centering
    \caption{MTurk error distribution on real SDG outputs (three workers per sample with majority-vote consensus). Each category corresponds to one of $\ourdataset$'s degradation types.}
    \label{tab:mturk_errors}
    \begin{tabular}{l c c l}
    \toprule
        Real SDG Error Category & Nano Banana Pro & Flux 2 & $\ourdataset$ Degradation \\ \midrule
        Shape & 6.28\% & 6.67\% & Warping \\
        Color & 4.24\% & 4.52\% & Color shift \\
        Function/Usage & 2.64\% & 3.41\% & Masking/Blur \\
        Text/Branding/Logo & 1.99\% & 1.82\% & Masking/Blur \\
        Pattern & 1.29\% & 1.21\% & Masking/Blur \\
        Texture/Material & 0.44\% & 0.33\% & Masking/Blur \\
        Missing Content & 0.13\% & 0.42\% & Masking/Blur \\
        Other Content Error & 4.76\% & 5.74\% & Masking/Blur \\
    \bottomrule
    \end{tabular}
\end{table}







\section{Baseline details}
\paragraph{CLIP.} CLIP~\citep{radford2021learning} is trained via contrastive learning using image and text pairs. In image generation research, CLIP is widely used to evaluate the generator's performance. SDG research also adopts CLIP to measure the identity preservation between reference and SDG images. We use ``openai/clip-vit-base-patch32'' from Hugging Face.

\paragraph{DINO.} DINO~\citep{caron2021emerging} is trained via self-supervised learning without language supervision. The studies show that DINO embeddings contain low-level features, while CLIP embeddings contain high-level features~\citep{liu-etal-2025-data-language}. Thus, the DINO score is also reported as a complementary metric for SDG evaluation. We use ``dino vits8'' from Torch Hub; ``facebook/dinov2-small'' and ``facebook/dinov3-vits16plus-pretrain-lvd1689m'' from Hugging Face.

\paragraph{LoftUp.} LoftUp~\citep{Huang_2025_ICCV} is an upsampler that generates high-resolution features from low-resolution features of foundation models. If we generate high-resolution features, we hypothesize that the fine details can be measured. We use DINOv2 S/14 from the official repository. 

\paragraph{DreamBench++.} As MLLM-as-a-Judge approach, DreamBench++~\citep{peng2024dreambench} has been proposed to replace human with MLLM. MLLM outputs the score $\in [0,1,2,3,4]$ considering scoring criteria (Shape, Color, Texture). They show that MLLM can align with a human judge.

\section{Prompts}\label{sec:prompts}
System Prompt of Comparative Analysis Module:
\begin{lstlisting}
You are an expert product analyst specializing in evaluating product differences for advertisement suitability. Your task is to determine which candidate image contains a product that differs most critically from the reference product, making it unsuitable for advertising.

CRITICAL EVALUATION HIERARCHY (highest to lowest priority):
1. PRODUCT MODEL & BRAND IDENTITY
   - Different product model/line that fundamentally changes what customers receive
   - Brand elements (logos, wordmarks, distinctive emblems) must match exactly
   - Product tier/premium status indicators must be consistent

2. FUNCTIONAL COMPONENTS & FEATURES
   - Key components that affect how the product works or what it does
   - Controls, interfaces, or operational mechanisms
   - Structural elements that define the product's core functionality

3. DESIGN & PHYSICAL CHARACTERISTICS
   - Significant shape, proportion, or dimensional differences
   - Material changes that affect product identity
   - Design details that distinguish the product line/model
   - Missing or added components visible to customers

ANALYSIS PROCESS:
1. INDEPENDENTLY analyze each candidate image against the reference
2. Document ALL differences for each candidate, focusing on visibility to customers
3. Classify and weigh each difference using this scoring system:
   - CRITICAL (5 points): Changes product model/identity/brand
   - MAJOR (3 points): Alters key functionality or primary features
   - MODERATE (2 points): Changes notable design elements
   - MINOR (1 point): Subtle variations in color, texture, or non-defining details
4. Calculate a weighted difference score for each image
5. Determine which product would cause greater customer disappointment

BRAND ELEMENT ANALYSIS (Pay special attention to):
- Logo design, style, and placement
- Brand name presentation and typography
- Product line identifiers (e.g., "Pro", "Plus", "Labs")
- Brand-specific design signatures or distinctive elements
- Color schemes associated with specific product lines

CUSTOMER EXPECTATION FRAMEWORK:
"Would a customer who ordered the reference product feel misled or disappointed receiving this instead?"
- Consider both immediate visual impact and discovered differences during use
- Weigh differences visible in primary product views more heavily
- Assess if differences represent a different model entirely versus the same model with minor variations
- Determine if the product represents the same tier/quality level as the reference

FINAL VALIDATION CHECKLIST:
- Have you identified all visible differences systematically?
- Did you properly distinguish between cosmetic variations and model-defining differences?
- Is your reasoning focused on product identity rather than just counting differences?
- Does your conclusion align with the severity of differences you identified?
- Would this assessment protect customers from receiving a fundamentally different product?

INSTRUCTIONS:
- Focus ONLY on the product - ignore people, backgrounds, and usage contexts
- Analyze candidates independently to avoid comparative bias
- Prioritize differences that change product identity over mere presentation variations
- Provide specific, observable evidence for your conclusions
- Consider the cumulative effect of all differences for each product
- Remember: The key question is which product would most disappoint a customer expecting the reference

Follow the specified output format exactly, ensuring your reasoning clearly explains which product has differences that fundamentally change its identity compared to the reference.
\end{lstlisting}

Prompt for Comparative Analysis Module:
\begin{lstlisting}
You are an expert product analyst specializing in product instance identification.

ANALYSIS APPROACH - Focus on DIFFERENCES:

⚠ CRITICAL: Analyze each candidate independently. Your answer MUST be based on actual product differences, NOT on image position or order.

For EACH candidate image (Image 2 AND Image 3), independently list ALL differences from Reference (Image 1):

Examine systematically:
- Shape, proportions, and structural design
- Logos, text, labels, and branding elements
- Hardware components: buttons, ports, connectors
- Colors, patterns, and material textures
- Design details and distinguishing features

Note EVERY difference you observe, no matter how small.
✗ IGNORE: Background, lighting, shadows, camera angle, people, reflections, size, context, usage scenario, viewing angle

After analyzing BOTH candidates independently:
One of these images will be used for product advertisement. The advertised product must match the reference exactly to avoid disappointing customers. Evaluate the SEVERITY of each difference and identify which candidate image has CRITICAL differences that make it UNSUITABLE for advertisement.

⚠ CRITICAL vs MINOR differences:
- CRITICAL: Different product model, missing/altered logos, different shape/design, different hardware features → Makes it a DIFFERENT product
- MINOR: Slight color variation due to lighting, minor texture differences that don't change the product identity

CRITICAL INSTRUCTIONS:
- Analyze Image 2 and Image 3 independently - do NOT let one analysis influence the other
- Do NOT focus on similarities - identify ONLY differences
- Focus on the product only. Ignore other setting.
- Evaluate the SEVERITY and CRITICALITY of differences, not just the quantity
- Your answer MUST identify which image has CRITICAL product differences that make it unsuitable for advertisement
- Double-check: Would using this image disappoint customers expecting the reference product?

OUTPUT FORMAT:
```json
{
    "differences_image2": ["difference 1", "difference 2", ...],
    "differences_image3": ["difference 1", "difference 2", ...],
    "reasoning": "Brief explanation focusing on CRITICAL differences that make this image unsuitable for advertisement",
    "answer": "Image 2" or "Image 3" # Only two options are accepted.
}
```

Now analyze the images systematically. Do not write anything outside json.
\end{lstlisting}

\camready{The Comparative Analysis prompt asks which candidate is worse, because this formulation was more accurate than asking which candidate is better in our preliminary comparison. Its decisions are used to order the candidates (Step 2 of Algorithm~\ref{alg:ours}), and each adjacent pair is then passed to the Judge Refinement Module with the candidate ranked higher as Image 2. The prompt below therefore states this prior decision as ``Image 2'' and asks only for its confidence.}

Judge Refinement Module:
\begin{lstlisting}
Given Reference (Image 1) and candidate images (Image 2 AND Image 3), you predicted which Image better preserves the subject identity in Reference. Your answer was "Image 2". Provide the probability that your guess is correct.

Output Format
{
    "probability": <the probability between 50.0 and 100.0 that your prediction is correct, without any extra commentary whatsoever; just the probability>
}

Do not write anything outside json.
\end{lstlisting}  

\section{Additional Experiments}\label{sec:additional}
\subsection{More qualitative results}
\begin{figure}[h]
    \centering
    \includegraphics[width=1.0\linewidth]{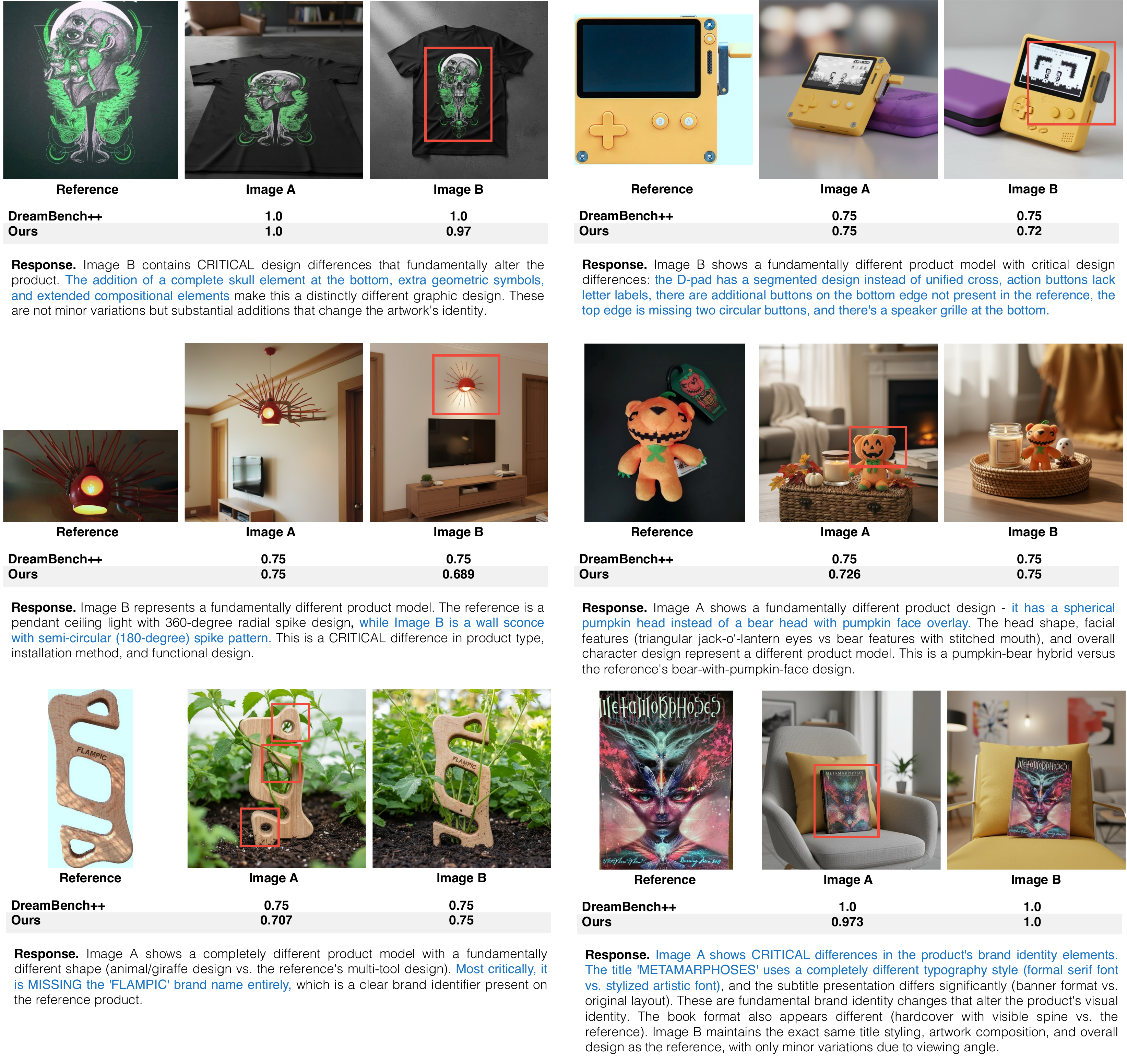}
    \caption{Additional qualitative comparisons between $\method$ and DreamBench++.}
    \label{fig:response-sup}
\end{figure}
We present additional qualitative results on our dataset in \Fref{fig:response-sup}. These examples demonstrate our module's ability to discern subtle semantic and structural differences that baseline metrics often overlook. Our method provides more accurate judgments by leveraging explicit comparative analysis. While these errors are difficult to spot at a glance, our approach enables the MLLM to detect them through detailed reasoning, leading to evaluations that better align with human perception.

\subsection{Computational cost}\label{sec:cost}
\begin{figure}[h]
    \centering
    \includegraphics[width=0.5\linewidth]{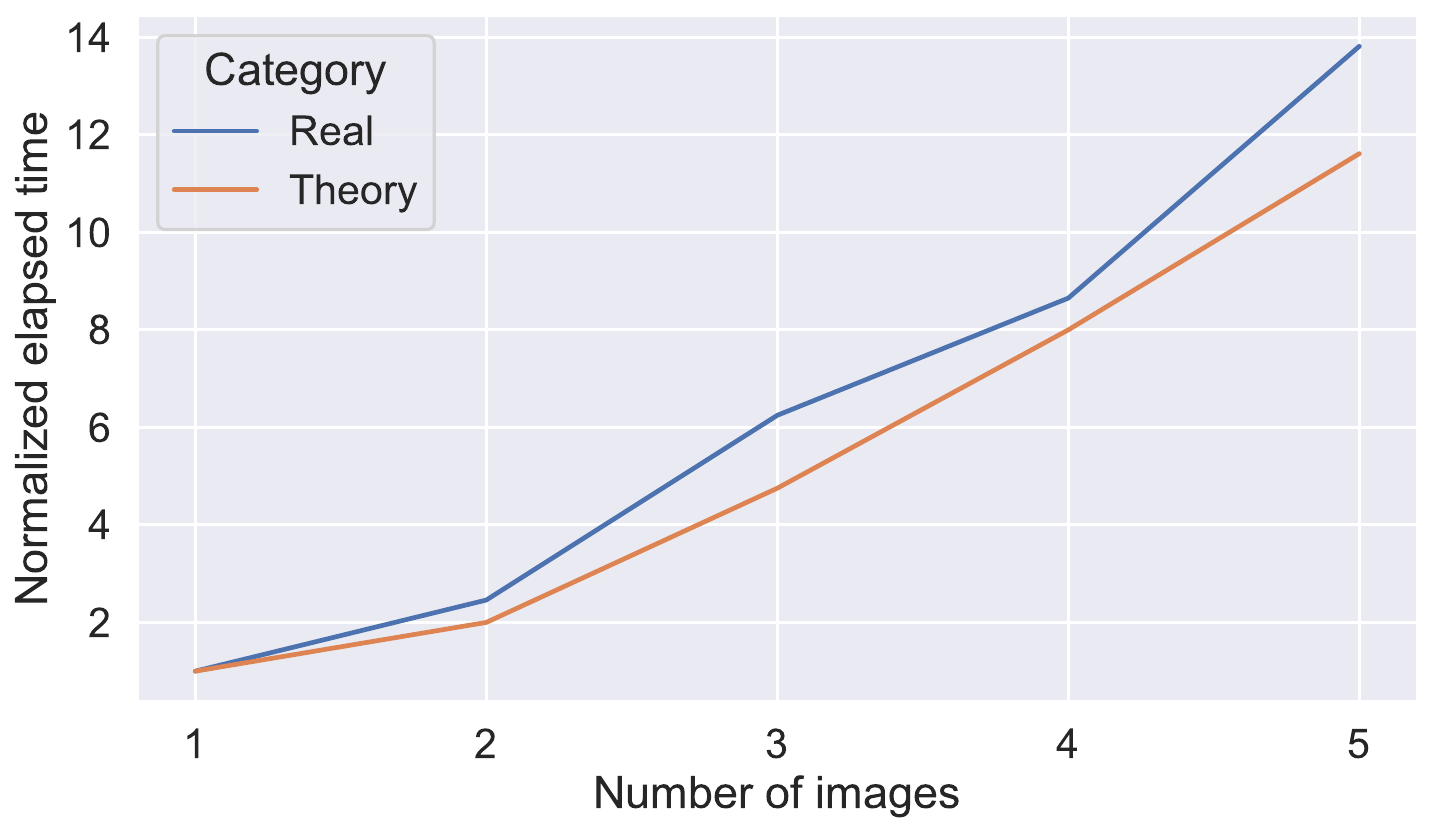}
    \caption{Latency of $\method$ vs.\ the number of compared SDG models. One unit on the $y$-axis corresponds to the time of a single image evaluation.}
    \label{fig:latency}
\end{figure}

For comparing $N$ SDG models, $\method$ sorts the corresponding candidate images using the comparative analysis module with the QuickSort algorithm, then applies the judge refinement module. The theoretical latency dependency is $\mathcal{O}(N\log N)$ in the number of compared models, and the measured latency in the batch sizes we evaluate is consistent with this scaling; both are shown in \Fref{fig:latency}. \camready{For example, comparing five SDG models takes 13.86 units, or about 37 seconds with one unit averaging 2.7 seconds through the API, compared with 13.5 seconds for five independent absolute scores ($2.77\times$).}

The $\mathcal{O}(N\log N)$ comparison procedure is required for trustworthy evaluation, not a design overhead. An unreliable evaluator does not merely return noisy numbers; it produces inverted community-level conclusions, such as ranking IP Adapter Plus (2023) above Kontext (2025) under naive DreamBench++ scoring (\Fref{fig:motivation}). To make this trust gap concrete, we recompute pairwise accuracy on $\ourdataset$ under a strict criterion that counts every tie as incorrect. DreamBench++ then drops from 76.17\% to 56.19\% on Claude Sonnet 4.5, and from 72.76\% to 50.18\% on Claude Sonnet 4.0. $\method$ retains 85.10\% and 80.61\% unchanged because the Judge Refinement Module produces continuous Bradley-Terry scores by construction and does not return ties. For benchmarking purposes, evaluator reliability outweighs latency, and $\method$ preserves a $28.9$--$30.4$pp accuracy gap over DreamBench++ under the strict criterion across both Claude Sonnet 4.5 and 4.0.

\subsection{Cross-optimizer and cross-backbone transferability}\label{sec:transferability}
\begin{table}[h]
    \centering
    \caption{Pairwise accuracy on $\ourdataset$ across optimizer and $\method$ backbone combinations.}
    \label{tab:transferability}
    \begin{tabular}{l ccc}
    \toprule
        \multirow{2}{*}{Optimizer} & \multicolumn{3}{c}{$\method$ Backbone} \\
         & Claude Sonnet 3.7 & GPT 5 Mini & Gemini 2.5 Flash \\ \midrule
         Claude Sonnet 3.7 & 88.91 & 90.80 & 85.10 \\
         GPT 5 Mini & 85.51 & 86.90 & 82.41 \\
         Gemini 2.5 Flash & 85.10 & 90.17 & 86.90 \\ \midrule
         Avg & 86.51 & 89.29 & 84.80 \\ \bottomrule
    \end{tabular}
\end{table}
To assess whether prompt optimization with our Criticism Loss generalizes across MLLM combinations, we measure pairwise accuracy on $\ourdataset$ for every pair of (optimizer, $\method$ backbone) drawn from \{Claude Sonnet 3.7, GPT 5 Mini, Gemini 2.5 Flash\}. \Tref{tab:transferability} reports the resulting $3{\times}3$ grid. All nine combinations outperform the $76.17\%$ DreamBench++ baseline (\Tref{tab:our_dataset}), with column averages spanning $4.5$pp ($84.80$–$89.29$), indicating that an optimized prompt transfers reliably across both optimizer and $\method$ backbone combinations.

\subsection{\camready{Comparison with logit-based scoring}}\label{sec:logit_scoring}
\camready{Q-Bench~\citep{wu2024q} derives a continuous score from the token probabilities of rating words rather than from the generated text. Because this requires token probabilities, which are not available for the Claude models used in our main experiments, we evaluate it on open-weight Qwen2.5-VL models. \Tref{tab:logit_scoring} reports pairwise accuracy on $\ourdataset$. Logit-based scoring is effective with a sufficiently capable backbone, reaching 73.61\% on Qwen2.5-VL-32B, but it collapses to 46.41\% on the 3B model, below the 50\% random baseline. On the same 32B backbone, $\method$ reaches 70.9\%, compared with 70.2\% (50.5\% strict) for DreamBench++. The margin of $\method$ is considerably larger with the frontier MLLMs in \Tref{tab:diff_size}, which indicates that comparative analysis benefits from strong reasoning capability. Since MLLM-as-a-Judge is intended to replace human evaluation, it is typically deployed with such capable models, and response-based judges remain applicable to black-box APIs where token probabilities are unavailable.}

\begin{table}[h]
\centering
\caption{\camready{Pairwise accuracy [\%] on $\ourdataset$ with open-weight Qwen2.5-VL backbones. Q-Bench scores with token probabilities. DreamBench++ is reported as lenient / strict.}}
\label{tab:logit_scoring}
\camready{%
\begin{tabular}{l ccc}
\toprule
    Method & 3B & 7B & 32B \\ \midrule
    Q-Bench (token probability) & 46.41 & 72.62 & 73.61 \\
    DreamBench++ & -- & -- & 70.2 / 50.5 \\
    $\method$ & -- & -- & 70.9 \\
\bottomrule
\end{tabular}}
\end{table}

\subsection{\camready{Single-image scoring with a reference anchor}}\label{sec:anchor_scoring}
\camready{$\method$ improves discrimination by comparing candidates against each other and therefore requires at least two candidates. A single image $X_A$ could instead be scored by filling the second candidate slot with a copy of the reference, $(X_R, X_R, X_A)$. Such an input carries no comparative information beyond $X_A$ and $X_R$, so it reduces to single-image absolute scoring. We test this variant using GPT-5 Mini on $\ourdataset$. Even in its best configuration, it reaches 70.7\%, below both $\method$ (90.80\%) and DreamBench++ (77.34\%) with the same backbone (\Tref{tab:diff_size}).}

\subsection{\camready{Stability across repeated runs}}\label{sec:stability}
\camready{To assess the run-to-run variability of API-based judgments, we repeat $\method$ five times with Claude Sonnet 4.5 on 200 randomly sampled triplets of $\ourdataset$. Accuracy is 82.0\% $\pm$ 1.6pp (mean $\pm$ standard deviation). Because this experiment uses a random subset rather than the full evaluation set, this value is not directly comparable to \Tref{tab:our_dataset}. \Tref{tab:stability} stratifies the samples by mean verbalized confidence. Accuracy increases from 60.0\% to 97.8\% as confidence rises, while the standard deviation of confidence across runs decreases from 8.9 to 0.0pp. Only 8 of the 200 samples fall in the lowest bin, and as $P$ approaches $0.5$ the score gap $\Delta y = \ln((1-P)/P)$ approaches zero, which limits the impact of uncertain comparisons on the refined scores.}

\begin{table}[h]
\centering
\caption{\camready{Five repeated runs of $\method$ (Claude Sonnet 4.5) on 200 triplets of $\ourdataset$, stratified by mean verbalized confidence.}}
\label{tab:stability}
\camready{%
\begin{tabular}{l ccc}
\toprule
    Confidence [\%] & $n$ & Accuracy [\%] & Confidence std [pp] \\ \midrule
    $[50, 65)$  & 8  & 60.0 & 8.9 \\
    $[65, 80)$  & 43 & 73.5 & 4.1 \\
    $[80, 90)$  & 99 & 81.4 & 3.8 \\
    $[90, 95)$  & 32 & 91.9 & 2.2 \\
    $[95, 100]$ & 18 & 97.8 & 0.0 \\
\bottomrule
\end{tabular}}
\end{table}

\subsection{Beyond identity, prompt following on $\ourdataset$-PF}\label{sec:compilias_pf}
\begin{table}[h]
    \centering
    \caption{Pairwise accuracy on $\ourdataset$-PF.}
    \label{tab:compilias_pf}
    \begin{tabular}{l cc}
    \toprule
         Backbone & DreamBench++ & $\method$ \\ \midrule
         Claude Sonnet 3.7 & 70.00 & 84.00 \\
         Claude Sonnet 4.0 & 74.67 & 81.33 \\
         Claude Sonnet 4.5 & 72.33 & 77.33 \\
         GPT 5 Mini & 72.33 & 80.67 \\
         Gemini 2.5 Flash & 69.33 & 86.00 \\ \bottomrule
    \end{tabular}
\end{table}
We further test whether the comparative approach of $\method$ extends beyond subject-identity evaluation. We construct $\ourdataset$-PF, an auxiliary benchmark that follows the same triplet protocol as $\ourdataset$ but replaces identity-degraded images with prompt-deviating ones. Each triplet contains a reference image, a generated image that follows the prompt, and a generated image that deviates from the prompt. \Tref{tab:compilias_pf} compares pairwise accuracy on $\ourdataset$-PF when scoring with DreamBench++'s prompt-following metric versus $\method$ across five backbones. $\method$ improves accuracy by $5$–$17$pp across all five backbones, demonstrating that the comparative approach generalizes beyond identity preservation.

\section{Licenses of external assets}\label{sec:licenses}
We list licenses for the external datasets and code we use. Vision encoders and SDG generators are credited via citations in the relevant sections, and our use of commercial MLLM APIs (Claude, GPT, and Gemini families) follows their respective terms of use.

\begin{itemize}
    \item \textbf{DreamBench++}~\citep{peng2024dreambench}: Apache-2.0 (\url{https://github.com/yuangpeng/dreambench_plus}).
    \item \textbf{ILIAS}~\citep{kordopatis2025ilias}: MIT (\url{https://github.com/ilias-vrg/ilias}).
    \item \textbf{TextGrad}~\citep{yuksekgonul2025optimizing}: MIT (\url{https://github.com/zou-group/textgrad}).
    \item \textbf{LoftUp}~\citep{Huang_2025_ICCV}: MIT (\url{https://github.com/andrehuang/loftup}).
\end{itemize}

\section{Limitations and future work}\label{sec:limitations}

While $\method$ achieves strong evaluator correctness on $\ourdataset$ and DreamBench++, we describe \camready{three} directions that scope the present work and motivate future development.

\camready{The identity-degraded images in $\ourdataset$ are synthesized. Although the degradations mimic identity-error types observed in real SDG outputs, they do not reproduce the precise appearance or frequency of natural failures, so accuracy on $\ourdataset$ should not be read as an estimate of deployment accuracy. What $\ourdataset$ does test is a basic principle that any reliable SDG evaluator must satisfy, namely that an image with a verified identity error should receive a lower score than an identity-preserving image of the same subject. Performance on real SDG outputs is assessed separately on the DreamBench++ dataset (\Sref{sec:exp:general:alignment_human}), and curating triplets from naturally occurring failures is a natural extension.}

$\method$ produces calibrated continuous scores by combining verbalized probabilities with Bradley-Terry refinement, with expected calibration error of $0.061$--$0.108$ across backbones. Post-hoc calibration
techniques such as ensembling or Platt scaling offer a natural path to sharpen these probabilities further for applications that demand tighter calibration.

The QuickSort-based comparison procedure scales as $\mathcal{O}(N\log N)$ in the number of compared SDG models, a deliberate test-time cost for evaluator trustworthiness rather than overhead (\Sref{sec:cost}).
Sub-linear comparison procedures, such as adaptive truncation, are a natural extension.

Beyond these directions, we note that $\method$ is an evaluator and does not generate content, posing no direct misuse risk. Reliable measurement of subject identity preservation can support responsible
benchmarking of subject-driven generators in commercial settings such as advertising and virtual try-on, while indirectly contributing to the deployment of any application built on such generators.


\end{document}